\documentclass[journal=psy]{CUP-JNL-DTM}
\usepackage[T1]{fontenc}
\usepackage{lmodern}
\usepackage[american]{babel}
\usepackage{csquotes}
\usepackage{amsmath,amssymb,graphicx,array,tabularx,enumitem,booktabs,siunitx}
\usepackage{microtype,setspace,placeins,flafter}
\usepackage{caption}
\newcommand{\colhead}[2]{\shortstack[c]{#1\\[-1pt]#2}}
\newcommand{\stackstat}[2]{\begin{tabular}[t]{@{}c@{}}\(#1\)\\[-3pt]{\scriptsize \(#2\)}\end{tabular}}
\newcolumntype{I}{>{\scriptsize\(}c<{\)}}
\usepackage[hidelinks]{hyperref}
\makeatletter
\renewcommand{\@ptsize}{2}
\renewcommand{\normalsize}{\@setfontsize\normalsize{12pt}{14.5pt}%
  \abovedisplayskip=10pt plus 2pt minus 4pt
  \belowdisplayskip=\abovedisplayskip
  \abovedisplayshortskip=2pt plus 2pt
  \belowdisplayshortskip=6pt plus 2pt minus 2pt
  \let\@listi\@listI}
\renewcommand{\small}{\@setfontsize\small{11pt}{13pt}}
\renewcommand{\sectionfont}{\normalfont\normalsize\bfseries\raggedright}
\renewcommand{\subsectionfont}{\normalfont\normalsize\bfseries\itshape\raggedright}
\renewcommand{\subsubsectionfont}{\normalfont\normalsize\bfseries\raggedright}
\renewcommand{\abstractfont}{\normalfont\normalsize}
\renewcommand{\abstractheadfont}{\normalfont\normalsize\bfseries}
\renewcommand{\keywordfont}{\normalfont\normalsize}
\renewcommand{\maketitle}{%
  \begin{center}
  \setstretch{1.04}%
  {\normalfont\fontsize{18}{22}\selectfont\bfseries\@title\par}
  \medskip
  {\normalfont\fontsize{13}{16}\selectfont\paperauthors\par}
  \smallskip
  {\small\paperaffiliations\par}
  \smallskip
  {\small\textsuperscript{*}\,Correspondence to
    \href{mailto:xingche.guo@uconn.edu}{xingche.guo@uconn.edu}\par}
  \end{center}
  \printabstract
  \medskip
  \printkeywords}
\makeatother
\normalsize
\AtBeginBibliography{\interlinepenalty=10000\relax}
\AtBeginDocument{\pagestyle{plain}\raggedbottom\doublespacing}

\newcommand{\states}{\{0,1\}}
\newcommand{\ind}{\mathbf{1}}
\newcommand{\given}{\,\vert\,}
\newcommand{\logit}{\operatorname{logit}}
\newcommand{\stars}{STARS-RL}
\newcommand{\papertitle}{Disentangling learning-rate shifts from strategy switches in human reward learning}
\newcommand{\paperkeywords}{Hidden Markov models, Iowa gambling task, Particle filtering, Probabilistic reward task, reinforcement learning}
\newcommand{\paperauthors}{%
  Xingche Guo\textsuperscript{1,2,*}, Yuan Bian\textsuperscript{3}, and Yuanjia Wang\textsuperscript{3,4}}
\newcommand{\paperaffiliations}{%
  \textsuperscript{1}\,Department of Statistics, University of Connecticut, Storrs, CT, USA\\
  \textsuperscript{2}\,Institute for the Brain and Cognitive Sciences, University of Connecticut, Storrs, CT, USA\\
  \textsuperscript{3}\,Department of Biostatistics, Columbia University, New York, NY, USA\\
  \textsuperscript{4}\,Department of Psychiatry, Columbia University, New York, NY, USA}
\jname{}
\hypersetup{pdftitle={\papertitle},pdfauthor={Xingche Guo, Yuan Bian, and Yuanjia Wang},pdfsubject={STARS-RL methodology and human reward learning},pdfkeywords={\paperkeywords}}

\begin{document}
\begin{Frontmatter}
\title{\papertitle}
\abstract{
In reward learning tasks, people can change both how strongly feedback updates their expectations and how strongly those expectations guide their choices. Standard reinforcement learning (RL) models hold both the choice policy and learning rate fixed, while recent RL--hidden Markov models (RL--HMMs) allow only the policy to switch across latent states. We introduce \emph{strategy and rate switching in reinforcement learning} (STARS-RL), a nested family of four RL--HMMs in which the policy, the learning rate, both, or neither can switch between fast- and slow-learning states while learned values carry over across transitions. State-dependent learning rates make values depend on the full state history, breaking standard forward recursion and rendering exact likelihood evaluation intractable. We address this via Monte Carlo maximum likelihood estimation, using particle filtering with ancestor tracing to estimate rates and policies jointly. In both Probabilistic Reward Task (PRT, \(n=527\)) and Iowa Gambling Task (IGT, \(n=617\)), we find a pattern mirroring an exploration-exploitation trade-off: people learn rapidly when relying on non-value cues, but update slowly when exploiting learned values. Allowing a second learning rate improved held-out PRT prediction across all four cohorts and achieved the lowest Bayesian information criterion in six IGT studies and a ten-study pooled analysis.}
\end{Frontmatter}
\clearpage

\section{Introduction}
\label{sec:intro}

Reinforcement learning (RL) models describe how the outcomes of past choices guide future decisions \citep{sutton2018}. In standard RL, behavior is governed by two components: a learning rule, in which a learning rate controls how strongly reward prediction errors (observed minus expected reward) update the chosen option's value, and a choice policy, which maps learned values and task cues to action probabilities. Standard models with one policy and one learning rate (1P1R) assume that this choice policy remains fixed throughout a session. Consequently, any shift in behavior (such as selecting a rewarding option more consistently) must be attributed solely to changes in learned values rather than to a change in how those values are used to decide.

Combining RL with a hidden Markov model (HMM) relaxes this assumption by allowing the choice policy itself to switch over time \citep{guo2025, li2024}. In a two-policy and one-rate (2P1R) RL--HMM, a latent state determines how a given set of learned values translates into choice. Related models use hidden states to distinguish value-guided choices from random responses \citep{guo2025} or to vary the relative influence of multiple decision rules \citep{venditto2024}.

However, 2P1R still restricts the agent to a single, fixed learning rate across states, forcing identical prediction errors to produce equal value updates regardless of the active policy. This assumption is often violated in practice: a decision-maker may alternate between exploiting the option with the best estimated payoff and exploring a less familiar alternative \citep{wilson2014, chen2021sex}, and equally surprising outcomes need not revise values by the same amount in both modes. In a reward-learning task with monkeys, \citet{ebitz2018} found that value updating accelerates during and shortly after exploratory phases.

To jointly capture changes in both choice and learning, we introduce \emph{strategy and rate switching in reinforcement learning} (\stars). 
In the full two-policy and two-rate model (2P2R), the same latent state selects the policy before a choice and the learning rate for the feedback that follows. Values carry over across switches, so feedback received under one strategy can still guide choices under another. Keeping two learning rates with a shared policy yields the fourth model, 1P2R (Table~\ref{tab:nested}).
In both two-rate models, we define the two latent states by their learning rates as the fast-learning and slow-learning states.

Generalizing 2P1R to state-dependent learning rates in 2P2R is computationally challenging. In a shared-rate model, a fixed learning rate and observed trials define a deterministic value trajectory regardless of the latent state sequence, keeping exact inference tractable. For example, \citet{guo2025} fitted a shared-rate RL-HMM using the forward-backward EM algorithm, and an alternative is to fit 2P1R by directly maximizing the marginal likelihood via the exact forward recursion \citep{rabiner1989}. In 2P2R, by contrast, learned values become path-dependent: distinct latent state histories weight past rewards differently and thus yield different value estimates. Because the standard HMM forward recursion can no longer merge these histories, exact evaluation would require enumerating all $2^T$ latent paths over $T$ trials, which is intractable. To overcome this bottleneck, we introduce a Monte Carlo maximum likelihood estimation (MC-MLE) procedure \citep{gelfand1993,geyer1994} initialized from the 2P1R solution. Specifically, we draw approximate posterior state trajectories via particle filtering with ancestor tracing \citep{kitagawa1996,doucet2000}, replay them under candidate parameters, and average the resulting likelihood ratios for each participant to jointly update both learning rates and choice policies.

We analyzed choices from 527 participants across two Probabilistic Reward Task (PRT) studies, in which participants discriminate between two stimuli under asymmetric probabilistic rewards, and 617 participants across ten Iowa Gambling Task (IGT) studies, in which participants repeatedly choose among four decks with differing gain-and-loss schedules \citep{trivedi2016embarc,sailer2024prt,steingroever2015igt}. We modeled the PRT choice policy as combining learned values (RL) with instruction-following (matching the displayed stimulus). The IGT choice policy combined learned deck values, a tendency to repeat the previous deck, and an adjustment for a net loss on the preceding draw. In the fitted fast-learning state, PRT choices favored the key matching the displayed stimulus, and IGT choices favored repeating the previous deck after a gain or tie even when deck values were equal. In the slow-learning state, choices in both tasks relied more strongly on the RL value function. Our finding reveals that accumulated values guided choices most strongly in the state that revised them least. 

This pattern mirrors an exploration-exploitation trade-off: relying on alternative cues rather than established values resembles an exploratory mode, whereas acting on learned values resembles an exploitative mode. Instead of updating at a single fixed rate, people appear to learn faster when exploring alternative cues, and much more slowly, or stop learning, when exploiting what they have learned.

The distinction between learning rates also matters when screening PRT sessions. In an earlier PRT analysis, \citet{guo2025} fitted 2P1R and excluded sessions with learning-rate estimates below $0.001$. When a single rate must describe both periods, a participant who weights feedback substantially early in a session and very little later can receive a near-zero estimate. We therefore retained all eligible PRT sessions and allowed the learning rate to vary across states.

We simulated PRT and IGT datasets with 60 or 120 participants to test whether the four models could identify which mechanism switched. When both the choice policy and the learning rate switched, the Bayesian information criterion (BIC) selected 2P2R in 99--100\% of PRT datasets and in every IGT dataset. Across all three IGT generating models and both sample sizes, BIC selected the generating model in 1,198 of 1,200 datasets. In both tasks, imposing a single policy when only choice strategy switched produced an apparent difference in learning rates. Allowing the policies to differ gave a median signed rate difference close to zero.

In summary, this paper makes three main contributions: (i) we introduce \stars{}, a nested family of RL--HMM models that allows both choice policies and learning rates to switch jointly across latent states; (ii) we develop an MC-MLE estimation algorithm based on particle filtering with ancestor tracing to overcome the computational intractability of path-dependent value trajectories; and (iii) we show that adding a second learning rate to a model with two choice policies improved held-out choice prediction in all four groups of PRT sessions and lowered BIC in the six individual IGT analyses and the pooled fit. Broadly, this work advances the understanding and quantification of human cognitive processes in sequential, reward-based decision making by disentangling shifts in how individuals learn from feedback from shifts in how they act on learned values. By providing a principled and generalizable framework for modeling dynamic learning and choice strategies, \stars{} offers a valuable tool for studying latent cognitive states across diverse behavioral tasks.

The remainder of the paper is organized as follows. Section~\ref{sec:model} presents the \stars{} methodology and specifies the full model for both the PRT and IGT. Section~\ref{sec:algorithm} details the estimation algorithm. Sections~\ref{sec:prt-data} and~\ref{sec:igt-data} present the empirical data analyses for the PRT and IGT, respectively. Section~\ref{sec:simulations} evaluates finite-sample estimation and model recovery through simulation studies, and Section~\ref{sec:discussion} concludes with a discussion.

\section{Methodology}
\label{sec:model}
\subsection{Single-policy, single-rate reinforcement learning (1P1R)}
\label{sec:generalmemory}
On trial \(t\), a subject observes the context \(S_t\) (which may be constant across trials), chooses an action \(A_t\) from a finite set \(\mathcal A\), and receives feedback \(R_t\). The baseline model uses one policy \(\pi_\psi\) and one reward learning rate \(\alpha\in[0,1]\) throughout the subject's record.

The subject begins each trial with memory \(V_t=(Q_t,H_t)\). A single function \(Q_t(s,a)\) records the learned value of action \(a\) in context \(s\). An optional component \(H_t\) retains other features of past trials used in choice. For a win--stay, lose--shift (WSLS) rule, \(H_t\) can record the previous action and whether it produced a win or a loss \citep{worthy2014}. It can also represent working memory (WM) for the most recent outcome of a stimulus--action pair \citep{collins2014}.

Given the current context \(S_t\) and pre-choice memory \(V_t\), the policy assigns each \(a\in\mathcal A\) the probability
\begin{equation}
 \Pr\nolimits_\theta(A_t=a\given S_t,V_t)=\pi_\psi(a\mid S_t,V_t),
 \qquad \theta=(\psi,\alpha,\eta_Q,\eta_H,\eta_0).
 \label{eq:policy}
\end{equation}
After feedback, the subject updates both memory components,
\begin{align}
 Q_{t+1}&=F_Q(Q_t,S_t,A_t,R_t;\alpha,\eta_Q), \label{eq:update}\\
 H_{t+1}&=F_H(H_t,S_t,A_t,R_t;\eta_H). \label{eq:historyupdate}
\end{align}
where \(F_Q\) and \(F_H\) are deterministic update rules for the learned value function and auxiliary history memory, respectively (see Section~\ref{sec:examples} for specific forms in the PRT and IGT). Here \(\psi\) governs choice, \(\eta_Q\) and \(\eta_H\) capture additional update features such as forgetting, and \(\eta_0\) specifies the initial memory \(V_1=v^\circ(\eta_0)\) when it is estimated.

We estimate one global parameter vector \(\theta\) for the \(N\) independent participants in each analysis (\(T_i\) trials for participant \(i\)). Our aim is to identify shared patterns of learning and choice. Individuals can still acquire different values from their own reward histories. In the switching models below, they can also differ in when they enter each state and how long they spend there (Sections~\ref{sec:rlhmm} and~\ref{sec:fullstars}).

\subsection{Examples of task-specific choice rules}
\label{sec:examples}
\subsubsection{Probabilistic reward task}
\label{sec:prthuys}
The probabilistic reward task (PRT) was developed to measure reward responsiveness in the study of anhedonia \citep{pizzagalli2005prt}. In the original task, a face briefly displays either a short or a long mouth, and participants press the key corresponding to the length they saw. Only correct responses can earn a reward, with correct identifications of one stimulus (rich) rewarded more frequently than those of the other (lean). Because the perceptual difference between the two stimuli is small, participants are often uncertain and may rely on past rewards when choosing. The resulting tendency to favor the rich key across both stimuli defines the response bias used to assess reward learning; see \citet{guo2024prt} for further details.

We code the rich stimulus--key pair as $1$ and the lean pair as $0$, so that $S_t,A_t\in\{0,1\}$ and a correct response corresponds to $A_t=S_t$. Feedback is coded as $R_t=1$ when a reward is received and $R_t=0$ otherwise.
Value updating follows the standard Rescorla--Wagner (RW) \(Q\)-learning rule \citep{sutton2018}. Before the first trial, we initialize \(Q_1 = q_0 I_2\), assigning initial value \(q_0\) to matching stimulus--key pairs and zero to mismatches, and set \(H_t \equiv 0\). After receiving feedback \(R_t\), only the value of the chosen stimulus--key pair is updated:
\begin{equation}
 Q_{t+1}(s,a)=Q_t(s,a)+\alpha\,\ind\{s=S_t,\,a=A_t\}\{R_t-Q_t(s,a)\}.
 \label{eq:huysupdate}
\end{equation}

For the choice policy, our five-parameter baseline adapts the belief model of \citet{huys2013}. Let \(\Delta Q_t(s)=Q_t(s,1)-Q_t(s,0)\) denote the learned value of the rich key relative to the lean key under stimulus \(s\). Because the two stimuli are difficult to distinguish, the policy pools this value contrast across both stimuli while assigning a separate weight to the instruction to press the matching key:
\begin{equation}
 \begin{aligned}
 \Delta\widetilde Q_t(s)&=\zeta\,\Delta Q_t(s)+(1-\zeta)\,\Delta Q_t(1-s),\\
 \pi_\psi(1\mid s,V_t)&=\logit^{-1}\!\left[(2s-1)\gamma+\rho\,\Delta\widetilde Q_t(s)\right],
 \end{aligned}
 \label{eq:prtchoice}
\end{equation}
where $\psi = (\gamma, \rho, \zeta)$.
Here \(\gamma\) captures the instruction weight favoring the matching key for either stimulus, \(\rho\) measures reward sensitivity, and \(\zeta\) weights the value contrast learned under the presented stimulus relative to the unpresented one. Together, the baseline model has five parameters \((\alpha,\rho,\gamma,\zeta,q_0)\), with \(\alpha,q_0\in[0,1]\), \(\rho,\gamma\geq0\), and \(\zeta\in[1/2,1]\).

\subsubsection{Iowa Gambling Task}
\label{sec:igt-example}
In the Iowa Gambling Task (IGT), participants repeatedly select from four decks, \(j \in \mathcal{D} = \{A, B, C, D\}\), to maximize cumulative earnings \citep{bechara1994}. Across trials \(t\), the context \(S_t\) remains constant, and each draw yields a net outcome \(R_t\) defined as the gain minus any penalty.

\citet{worthy2013igt} compared models separately for 41 participants. By Akaike's information criterion, 20 were best fit by win-stay, lose-shift, 19 by reinforcement learning (including 17 by prospect valence learning with decay), and two by fixed deck probabilities. We draw on this result by allowing both learned deck values and the outcome of the preceding draw to influence each choice.

The learning target on draw \(t\) is
\begin{equation*}
 u_t = \ind\{R_t > 0\} - \lambda\,\ind\{R_t < 0\},
\end{equation*}
so that a tie (\(R_t = 0\)) yields \(u_t = 0\).
Let \(Q_t(j)\) denote the learned value of deck \(j\). In \(H_t=(K_t,W_t)\), \(K_t(j)\) counts consecutive draws from \(j\) with geometric discounting, and \(W_t(j)\) indicates whether the last draw was a net loss on \(j\). The choice policy is
\begin{equation}
 \pi_\psi(j\mid S_t,V_t)
 =\frac{\exp\{\rho_Q Q_t(j)+\kappa K_t(j)-\delta W_t(j)\}}
       {\sum_{\ell\in\mathcal D}\exp\{\rho_Q Q_t(\ell)+\kappa K_t(\ell)-\delta W_t(\ell)\}},
 \label{eq:igtpolicy}
\end{equation}
where $\psi = (\rho_Q, \kappa, \delta)$.
Here \(\rho_Q\) weights learned values and \(\kappa\) weights repetition. At fixed \(Q_t,K_t\), the odds of repeating the last deck relative to any other deck are \(\exp(-\delta)\) times as large after a net loss as after a gain or tie. 

Each deck is initialized with \(Q_1(j)=K_1(j)=W_1(j)=0\) and choice probability \(1/4\). After draw \(t\), the three memory components update as
\begin{equation*}
 \begin{array}{@{}l@{\qquad}c@{\qquad}c@{}}
  \toprule
  \text{Memory} & \text{Chosen deck }(j=A_t) & \text{Other decks }(j\ne A_t)\\
  \midrule
  Q_{t+1}(j) & Q_t(j)+\alpha[u_t-Q_t(j)] & (1-\phi_Q)Q_t(j)\\
  K_{t+1}(j) & 1+(1-\xi)K_t(j)           & 0\\
  W_{t+1}(j) & \ind\{R_t < 0\}           & 0\\
  \bottomrule
 \end{array}
\end{equation*}
Thus, a net loss can change the next choice in two ways. It can lower the learned value of the chosen deck (i.e., $Q_{t+1}(j)$), and it can discourage an immediate return to that deck through the choice policy (i.e., $W_{t+1}(j)$).
The learned value moves toward \(u_t\) at rate \(\alpha\), and unchosen values decay toward zero at rate \(\phi_Q\) \citep{ito2009}. The seven parameters satisfy \(\alpha,\phi_Q,\xi\in[0,1]\), \(\rho_Q,\kappa,\lambda\geq0\), and \(\delta\in\mathbb R\). Switching can affect the policy weights \((\rho_Q,\kappa,\delta)\), the learning rate \(\alpha\), or both. The loss weight \(\lambda\), forgetting rate \(\phi_Q\), and repetition decay \(\xi\) are shared across states.

\subsection{Two-policy, single-rate RL--HMM (2P1R)}
\label{sec:rlhmm}

A reinforcement-learning hidden Markov model (RL--HMM) captures changes in choice strategy through a discrete latent state \citep{guo2025,venditto2024,li2024}. Consider the two-policy, single-rate model (2P1R), which pairs two choice policies with one reward learning rate \(\alpha\). Let \(U_t\in\states\) denote the latent state in effect \emph{before} choice \(t\), with initial state probabilities \(\nu_k=\Pr(U_1=k)\) and transition matrix \(C=(c_{k\ell})\):
\begin{equation}
 \Pr(U_{t+1}=\ell\given U_t=k)=c_{k\ell},
 \qquad c_{k0}+c_{k1}=1.
 \label{eq:transition}
\end{equation}
Given \(U_t=k\), the participant follows policy \(\pi_{\psi_k}\) using the same inputs as in equation~\eqref{eq:policy}, yielding the conditional choice model
\begin{equation}
 \Pr\nolimits_\theta(A_t=a\given S_t,V_t,U_t=k)=\pi_{\psi_k}(a\given S_t,V_t),
 \qquad k\in\states.
 \label{eq:statepolicy}
\end{equation}
In the PRT, state \(k\) has its own instruction weight \(\gamma_k\), reward sensitivity \(\rho_k\), and stimulus weight \(\zeta_k\) in equation~\eqref{eq:prtchoice}. In the IGT, the state-specific coefficients in equation~\eqref{eq:igtpolicy} are the value weight \(\rho_{Q,k}\), the repetition weight \(\kappa_k\), and the lose--shift coefficient \(\delta_k\). In both tasks, the shared policy parameter \(\psi\) is replaced by \((\psi_0,\psi_1)\), and the Markov chain introduces the parameters \((\nu_1,c_{01},c_{10})\).

In the PRT, for example, the two states can assign different probabilities to the rich key given identical pre-choice values; however, once that key is chosen and rewarded under the same stimulus, both states incorporate the same fraction \(\alpha\) of the prediction error. More generally, because the initial memory and update parameters are shared across states, the observed trial sequence determines a single value trajectory regardless of the latent state path, while only the choice policy can switch.

\subsection{Two-policy, two-rate STARS-RL (2P2R) and nested models}
\label{sec:fullstars}
\begin{figure}[!htbp]
\centering
\setstretch{1}
\includegraphics[width=\linewidth]{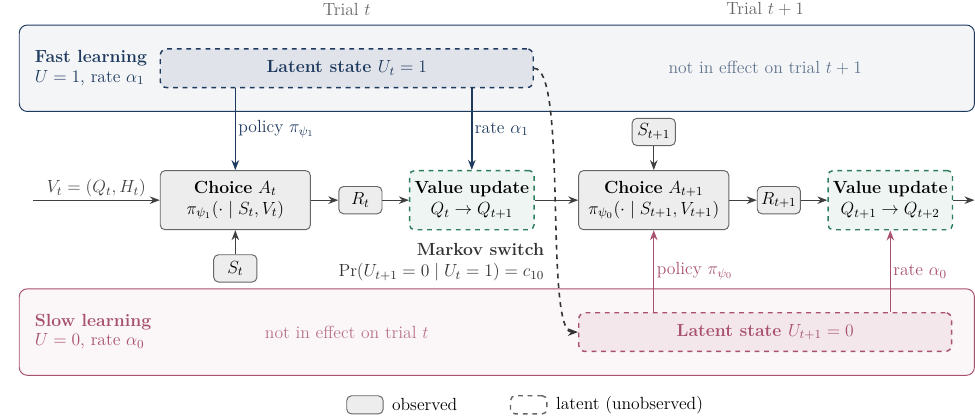}
\caption{Two-policy, two-rate STARS-RL (2P2R) over two consecutive trials, with a switch from the fast- to the slow-learning state. The pre-choice state \(U_t\) selects both the policy \(\pi_{\psi_{U_t}}\) for choice \(A_t\) and the learning rate \(\alpha_{U_t}\) applied to feedback \(R_t\). Values carry over across the switch, so \(Q_{t+1}\), updated at the fast rate, guides the slow-state choice \(A_{t+1}\). Solid boxes are observed (\(S_t\), \(A_t\), \(R_t\)); dashed boxes are latent. The states \(U_t\) are never observed, and with two learning rates the values \(Q_t\) depend on the unobserved state path.}
\label{fig:stars-policy-rate}
\end{figure}

To allow both choice strategy and learning rate to switch jointly, the full \stars{} model (2P2R) uses the same pre-choice latent state \(U_t=k\) to select both the policy \(\pi_{\psi_k}\) for the current choice and the learning rate \(\alpha_k\) applied to the ensuing feedback (Figure~\ref{fig:stars-policy-rate}). For example, if the state switches from fast to slow after trial \(t\), the slow-state policy uses the values \(Q_{t+1}\) just updated at the fast rate.

The value update becomes
\begin{equation}
 Q_{t+1}=F_Q(Q_t,S_t,A_t,R_t;\alpha_k,\eta_Q),\qquad k=U_t.
 \label{eq:fullupdate}
\end{equation}
In the PRT, equation~\eqref{eq:huysupdate} generalizes to
\[
 Q_{t+1}(s,a)=
 \begin{cases}
 Q_t(s,a)+\alpha_{U_t}\bigl[R_t-Q_t(s,a)\bigr], & (s,a)=(S_t,A_t),\\
 Q_t(s,a), & \text{otherwise}.
 \end{cases}
\]
Each participant carries this shared value function across state switches; consequently, the same sequence of choices and rewards can yield different learned values along different latent state paths.

Both states share the initial memory and all remaining update parameters, while history updates and latent state transitions follow equations~\eqref{eq:historyupdate} and~\eqref{eq:transition}, respectively. When the two learning rates differ, we refer to the state with the larger rate as the \emph{fast-learning state} and the one with the smaller rate as the \emph{slow-learning state} (\(U_t=1\) and \(U_t=0\), respectively, in our applications), with each state's policy determining which actions it favors.
This nested structure enables targeted model comparisons (Table~\ref{tab:nested}): comparing 2P2R with 2P1R tests whether a second learning rate improves fit given two policies, whereas comparing 2P2R with 1P2R tests whether a second policy improves fit given two learning rates.

\begin{table}[htbp]
\centering
\caption{Nested family of four models, indexed by the number of choice policies (P) and reward learning rates (R).}
\label{tab:nested}
\small
\renewcommand{\arraystretch}{1.22}
\begin{tabularx}{\linewidth}{@{}l>{\raggedright\arraybackslash}X>{\raggedright\arraybackslash}X@{}}
\toprule
 & \textbf{One learning rate} & \textbf{Two learning rates}\\
\midrule
\textbf{One policy}   & \textbf{1P1R}: Standard RL & \textbf{1P2R}: Rate-switching RL--HMM \\
\textbf{Two policies} & \textbf{2P1R}: Policy-switching RL--HMM & \textbf{2P2R}: Full \stars{} \\
\bottomrule
\end{tabularx}
\end{table}

\section{Estimating STARS-RL from choices}
\label{sec:algorithm}
We first fit a two-rule RL--HMM with a common learning rate (2P1R). We then allow the rates to differ and alternate between two operations. Given the current parameters, we sample possible state histories for each subject. Given those histories fixed, we update the parameters by Monte Carlo maximum likelihood (MC-MLE).

\subsection{Fit the common-rate RL--HMM}
\label{sec:sharedfit}
Fix \(\theta\) with \(\alpha_0=\alpha_1=\alpha\). For one subject, \(\mathcal F_t^-=\sigma(S_{1:t},A_{1:t-1},R_{1:t-1})\) contains the current context and all preceding trials. This history determines \(v_t=(q_t,h_t)\) by equations~\eqref{eq:update} and~\eqref{eq:historyupdate}. Write \(e_{t,k}^{\theta}(v)=\pi_{\psi_k}(a_t\mid s_t,v)\) for the probability of the observed action under rule \(k\) in equation~\eqref{eq:statepolicy}.
\begin{equation}
 \begin{alignedat}{2}
 &\text{Before observing }a_t\qquad & b_t(k)&=\Pr\nolimits_\theta(U_t=k\mid\mathcal F_t^-),\\
 &\text{Probability of }a_t & d_t&=\Pr\nolimits_\theta(A_t=a_t\mid\mathcal F_t^-)
       =\textstyle\sum_{j=0}^1 b_t(j)e_{t,j}^{\theta}(v_t),\\
 &\text{After observing }a_t & f_t(k)&=\Pr\nolimits_\theta(U_t=k\mid\mathcal F_t^-,A_t=a_t)
       =b_t(k)e_{t,k}^{\theta}(v_t)/d_t .
 \end{alignedat}
 \label{eq:sharedfit}
\end{equation}
Observing \(a_t\) updates belief about the same state \(U_t\) from \(b_t(k)\) to \(f_t(k)\). The predictive probability \(d_t\) normalises this update and contributes \(\log d_t\) to the choice log likelihood. Start at \(b_1(k)=\nu_k\) and predict the next state by \(b_{t+1}(\ell)=\sum_{k=0}^1 f_t(k)c_{k\ell}\). We recompute the memories and forward probabilities at each candidate and maximise \(\sum_{i,t}\log d_{it}\) over the common rate, both rules, the chain and any free memory parameters \citep{rabiner1989}.

In the PRT we fit the initial correct-key logit \(\gamma_k+(2\zeta_k-1)\rho_k q_0\) and the reward gain \(\alpha\rho_k\). A positive gain at a fitted common rate of zero denotes the likelihood limit as \(\alpha\downarrow0\) and \(\rho_k\to\infty\). The exact common-rate fit provides a starting point for the two-rate model. Additional starts separate the rates and try pairing each fitted rule with the faster rate.

\subsection{Alternate sampling histories and updating parameters}
\label{sec:mcmle}
With two rates, consider one possible state history \(u=(u_1,\ldots,u_{T_i})\) for subject \(i\). Its value on trial \(t\) is determined by the states \emph{before} \(t\). The current state \(u_t\) scores the action with its choice rule, then updates the value with its learning rate. Write \(v_{it}^{\theta}(u_{1:t-1})\) for the resulting pre-choice memory. The contribution of this path and the marginal likelihood are
\begin{align}
 J_i(\theta,u)
 &=\nu_{u_1}\!
   \left(\prod_{t=2}^{T_i}c_{u_{t-1}u_t}\right)
   \prod_{t=1}^{T_i}e_{it,u_t}^{\theta}\!\left(v_{it}^{\theta}(u_{1:t-1})\right), \nonumber \\
 L_i(\theta)&=\sum_{u\in\states^{T_i}}J_i(\theta,u),\qquad
 \ell(\theta)=\sum_{i=1}^{N}\log L_i(\theta).
 \label{eq:marginal}
\end{align}
Under the task design, stimulus and feedback probabilities depend only on observable events and are free of \(\theta\), so they factor out of the sum over state histories. In each PRT group, a participant contributes one first block. Each block starts with the common value table \(Q_1=q_0 I_2\) and initial state probabilities \(\nu\), estimated across participants.

The sum in equation~\eqref{eq:marginal} contains \(2^{T_i}\) possible histories. We approximate the change in this likelihood in three steps.
\begin{enumerate}
\item \textbf{Draw histories at a reference fit.}
At outer iteration \(r\), choose a reference \(\vartheta\), usually the current fit \(\theta^{(r)}\). For each subject, draw \(M\) complete histories \(u_i^{(m)}\) targeting the posterior given the contexts, choices and feedback observed over all \(T_i\) trials,
\begin{equation}
 P_{\vartheta}(U_i=u\mid\mathcal D_i)
      =J_i(\vartheta,u)/L_i(\vartheta),
 \qquad \mathcal D_i=\sigma\bigl(S_{it},A_{it},R_{it}:1\le t\le T_i\bigr).
 \label{eq:pathposterior}
\end{equation}
At a common-rate reference, forward filtering followed by backward sampling gives exact draws (Supplementary Section~\ref{app:commonpaths}). At an unequal-rate reference, use the particle sampler in Section~\ref{sec:particles}. Save each path and its \(\log J_i(\vartheta,u_i^{(m)})\).
\item \textbf{Update the parameters on those histories.}
For each candidate \(\theta\), start again at its initial memory and replay every saved history with the candidate learning rates and other update parameters. Evaluate both choice rules along their respective trials. Use bounded L-BFGS-B \citep{byrd1995} with the gradient in Supplementary Section~\ref{app:ratio} to maximise
\begin{equation}
 \widehat D_r(\theta)=\sum_{i=1}^{N}\log\!\left[
   \frac{1}{M}\sum_{m=1}^{M}
   \frac{J_i(\theta,u_i^{(m)})}{J_i(\vartheta,u_i^{(m)})}
 \right].
 \label{eq:mcmleobjective}
\end{equation}
The optimiser holds the sampled states and reference denominators fixed while updating the rates, rule coefficients, transition probabilities and other free parameters jointly. Averaging the ratios within each subject and then taking the logarithm estimates \(\ell(\theta)-\ell(\vartheta)\) \citep{geyer1994}. Supplementary Section~\ref{app:ratio} gives the identity and gradient.
\item \textbf{Repeat Steps~1 and~2 until convergence.}
If the Step~2 proposal lowers the objective on the same histories or puts too much weight on a few paths, halve the proposed parameter change and check again. Accept a supported update as \(\theta^{(r+1)}\), or keep \(\theta^{(r)}\) if none is found. Return to Step~1 to draw fresh histories using this fit, then repeat Step~2 to reoptimise the parameters with those histories fixed. Increase the particle and path counts as needed. Stop when successive supported updates change the learning rates and estimated log likelihood only slightly, then check the endpoints independently.
\end{enumerate}

\subsection{Draw state histories with a particle filter}
\label{sec:particles}
Our goal is to sample complete state histories from \(P_\vartheta(U_{i,1:T_i}\mid\mathcal D_i)\), the posterior given subject \(i\)'s full record in equation~\eqref{eq:pathposterior}. With unequal rates, we obtain \(M\) approximate draws by filtering \(K\) particles forward and tracing selected particles backward. Each starts at the initial memory with weight \(1/K\). Write \(v_t^{(j)}\) and \(\bar w_{t-1}^{(j)}\) for particle \(j\)'s memory and weight on entering trial \(t\).

\begin{enumerate}
\item \textbf{Sample the current state using the observed action.}
Let \(b_t^{(j)}(k)\) be \(\nu_k\) on trial \(t=1\) and \(c_{u_{t-1}^{(j)}k}\) otherwise, all at \(\vartheta\). To obtain the probability \(p_t^{(j)}(k)\) of drawing state \(k\) after observing \(a_t\), multiply the prior by the choice probability and normalise,
\begin{equation}
 m_t^{(j)}(k)=b_t^{(j)}(k)e_{t,k}^{\vartheta}(v_t^{(j)}),\qquad
 \kappa_t^{(j)}=\sum_{k=0}^1 m_t^{(j)}(k),\qquad
 p_t^{(j)}(k)=\frac{m_t^{(j)}(k)}{\kappa_t^{(j)}}.
 \label{eq:proposal}
\end{equation}
Draw \(u_t^{(j)}\) from \((p_t^{(j)}(0),p_t^{(j)}(1))\) \citep{doucet2000}. The recorded choice provides evidence about the state that preceded it.
\item \textbf{Apply the feedback and weight the particle.}
If the sampled state is \(k\), update \(Q_t^{(j)}\) at rate \(\alpha_k\) and \(H_t^{(j)}\) using the recorded feedback (equations~\eqref{eq:fullupdate} and~\eqref{eq:historyupdate}). The particle's weight uses \(\kappa_t^{(j)}\), the probability it assigned to the action \emph{before} drawing \(k\). Supplementary Section~\ref{app:particleweight} derives this weight. The predictive probability and the normalised weights before resampling are
\begin{equation*}
 \widehat d_t=\sum_{j=1}^K\bar w_{t-1}^{(j)}\kappa_t^{(j)},\qquad
 w_t^{(j)}=\frac{\bar w_{t-1}^{(j)}\kappa_t^{(j)}}{\widehat d_t}.
\end{equation*}
\item \textbf{Select terminal particles and trace their ancestors backward.}
For \(t<T_i\), let \(\bar w_t^{(j)}\) denote the weight carried into trial \(t+1\). If the filtering effective sample size \(1/\sum_j(w_t^{(j)})^2\) falls below \(K/2\), systematically resample \(K\) particles with their memories and set \(\bar w_t^{(j)}=1/K\) for each new particle. Otherwise retain the particles with \(\bar w_t^{(j)}=w_t^{(j)}\). Record each child's parent index, using its own index when carried forward. At \(T_i\), select \(M\) terminal indices by systematic sampling with weights \(w_{T_i}^{(j)}\). Each selected index \(j_{T_i}\) fixes one path. Follow the stored parents \(j_{t-1}=\operatorname{par}_t(j_t)\) back to trial~1 to recover \((u_1^{(j_1)},\ldots,u_{T_i}^{(j_{T_i})})\) for equation~\eqref{eq:mcmleobjective}.
\end{enumerate}
Several paths may share early ancestors. For long records, check ancestry across independent runs and increase \(K\) if few early histories survive. Under the one-rule, two-rate restriction, the choice factor is the same for both states at a given memory, so \(p_t^{(j)}(k)=b_t^{(j)}(k)\). Later choices distinguish the values produced by the two rates. At a common-rate reference, the exact backward sampler draws each preceding state from its conditional distribution (Supplementary Section~\ref{app:commonpaths}).

\subsection{Compare fits and infer switches}
\label{sec:stateinference}
At each candidate endpoint, run fresh independent filters. A single filter estimates the subject likelihood by \(\widehat L_i=\prod_t\widehat d_{it}\). With \(B\) independent evaluations, compare endpoints using
\begin{equation*}
 \widehat\ell(\theta)=\sum_{i=1}^{N}\log\!\left[
     \frac{1}{B}\sum_{b=1}^{B}\widehat L_i^{(b)}(\theta)\right].
\end{equation*}
Average on the likelihood scale for each subject. Assess the variation across runs and increase \(K\) if it could change the ranking. The one-rule, one-rate model has a direct RL likelihood. For two rules, include the exact common-rate fit from equation~\eqref{eq:sharedfit} among the candidate endpoints for the full model. Both two-rate models use the same MC-MLE, tying the rule parameters for the one-rule restriction. Score the same choices throughout. To predict a held-out trial given the participant's preceding choices and feedback, let \(\mathcal F_t^-\) contain the earlier trials and current context \(S_t\), and let \(e_{t,k}^{\hat\theta}(v;a)\) be the fitted policy's probability for action \(a\). Averaging over the incoming particles predicts the next choice,
\begin{equation*}
 \widehat P(A_t=a\mid\mathcal F_t^-)
   =\sum_{j=1}^{K}\bar w_{t-1}^{(j)}
         \sum_{k=0}^{1} b_t^{(j)}(k)\,
             e_{t,k}^{\hat\theta}(v_t^{(j)};a).
\end{equation*}

To locate switches retrospectively, generate fresh paths at the selected \(\hat\theta\) using the full record. The smoothed probability of state \(k\) at trial \(t\) and the probability of a switch between consecutive trials in a session are
\begin{equation*}
 \begin{aligned}
 \widehat P(U_{it}=k\mid\mathcal D_i)&=\frac1M\sum_{m=1}^M\ind\{u_{it}^{(m)}=k\},\\
 \widehat P(U_{it}\ne U_{i,t+1}\mid\mathcal D_i)&=
    \frac1M\sum_{m=1}^M\ind\{u_{it}^{(m)}\ne u_{i,t+1}^{(m)}\}.
 \end{aligned}
\end{equation*}
Future choices can inform both probabilities because the selected paths extend to the end of the record.

\section{Application to the probabilistic reward task}
\label{sec:prt-data}

\vspace{-0.6em}

In the probabilistic reward task (PRT), the two mouth lengths appeared equally often, while correct rich responses were scheduled for reward three times as often as correct lean responses (Figure~\ref{fig:prt-states}A) \citep{pizzagalli2005prt}. We analyzed all 677 available first-block sessions, totaling 66,480 choices from 527 participants across four groups. Specifically, we fitted all four models separately to EMBARC patients with major depression at baseline (209 sessions) and at week~1 by treatment assignment (83 placebo, 80 sertraline) \citep{trivedi2016embarc}, as well as to 305 sessions pooled across four feedback conditions from \citet{sailer2024prt}. 
Each EMBARC session comprised two blocks of 100 trials, whereas each Sailer session comprised three blocks of 96 trials.

\begingroup
\begin{figure}[p!]
\captionsetup{font={small,stretch=1},skip=2pt}
\centering
\includegraphics[width=\linewidth,height=.85\textheight,keepaspectratio]{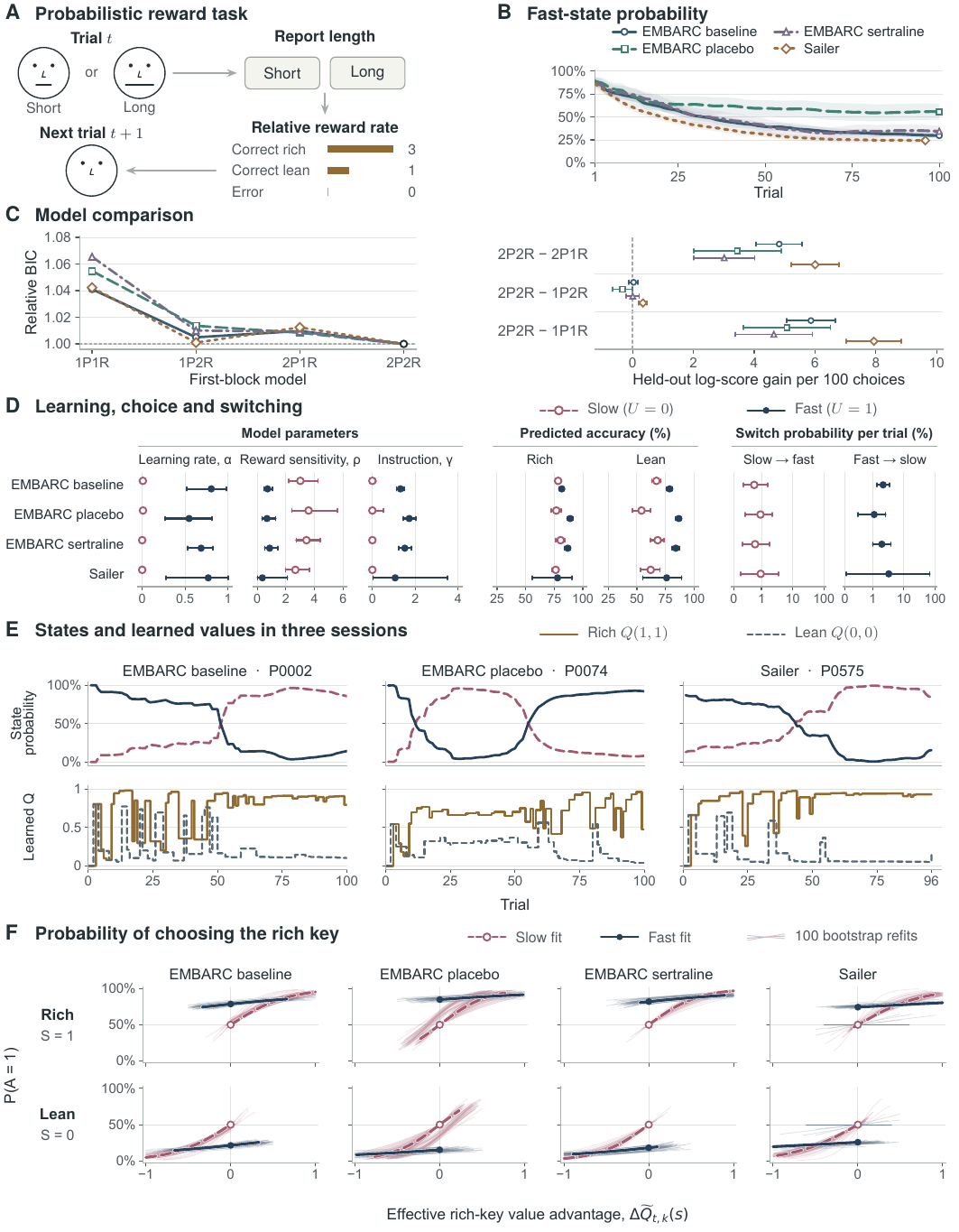}
\caption{\textbf{Stimulus-guided choice during fast updating and value-guided choice during slow updating in the probabilistic reward task (PRT).}
\textbf{A}. Demo of the PRT.
\textbf{B}. Mean fast-state probabilities across participants.
\textbf{C}. Left, first-block BIC per choice relative to 2P2R. Right, 2P2R log-score gain per 100 held-out choices with pointwise 95\% participant-paired \(t\) intervals. 
\textbf{D}. Full-sample estimates with pointwise 95\% intervals from 100 participant-level 2P2R bootstrap refits per group. 
\textbf{E}. State posteriors and mean post-feedback Q-values in three sessions. 
\textbf{F}. Fitted policies (dark) and all 100 bootstrap refits (pale) over feasible contrasts. Dots mark equal effective values.}
\label{fig:prt-states}
\end{figure}
\endgroup

Both first-block fit and prediction of later choices favored two learning rates. Whether the model included one or two policies, allowing the learning rate to switch lowered the Bayesian information criterion (BIC) in every group (Figure~\ref{fig:prt-states}C, left). Treating each choice as one observation, 2P2R outperformed the runner-up by 109.5 BIC units at baseline, 66.8 for placebo, 70.9 for sertraline, and 32.5 in the Sailer group. To assess predictive performance, we held the first-block parameters fixed and carried each participant's history forward to predict later choices. Per 100 held-out choices, 2P2R improved the log score by 3.01--6.00 units over 2P1R and by 4.64--7.94 units over 1P1R (Figure~\ref{fig:prt-states}C, right). Thus, a second learning rate improved prediction even when the choice policy was already free to switch, whereas adding a second policy to a two-rate model yielded negligible changes (\(-0.33\) to \(+0.34\) units per 100 choices).

Under 2P2R, the mean posterior probability of being in the fast-learning state declined from 86.5--89.3\% on the first trial to 24.4--55.7\% on the last (Figure~\ref{fig:prt-states}B). In every group, the estimated per-trial probability of leaving the fast state (\(c_{10}\), 1.12--3.27\%) exceeded that of leaving the slow state (\(c_{01}\), 0.74--0.97\%). Figure~\ref{fig:prt-states}E illustrates three representative sessions: the top panels display the posterior probabilities of the fast- and slow-learning states across trials, and the bottom panels plot the corresponding value trajectories \(Q_t(1,1)\) and \(Q_t(0,0)\). During periods dominated by the slow-learning state, these value trajectories remain nearly flat, reflecting the very small learning rate in that state.

Across all four PRT groups, the fitted policies exhibited a consistent contrast between the two states (Figure~\ref{fig:prt-states}D): the fast-learning state (\(U_t=1\)) favored the key matching the displayed mouth (smaller reward sensitivity \(\rho_1\) larger instruction weight \(\gamma_1\)), whereas the slow-learning state (\(U_t=0\)) relied much more heavily on learned values (larger reward sensitivity \(\rho_0\) and smaller instruction weight \(\gamma_0\)). Viewed through an exploration--exploitation lens, this pattern suggests that participants rapidly revise value estimates while attending primarily to sensory instructions, but update those estimates much more slowly when exploiting accumulated rewards to guide their choices.

Figure~\ref{fig:prt-states}F compares their rich-key choice probabilities at the same effective value difference \(x=\Delta\widetilde Q_{t,k}(s)=\zeta_k\Delta Q_t(s)+(1-\zeta_k)\Delta Q_t(1-s)\):
\begin{equation*}
 \Pr\big(A_t=1\mid S_t=s,\,U_t=k,\,\Delta\widetilde Q_{t,k}(s)=x\big)
 = \operatorname{logit}^{-1}\!\big((2s-1)\gamma_k+\rho_k x\big).
\end{equation*}
When effective values are equal (\(x=0\)), only the direct stimulus term remains: the fitted fast-state policy chose the matching key with probability 74.3--84.8\%, whereas the slow-state policy assigned it probability 50.0\% across all groups (\(\hat\gamma_0=0\)). To quantify the contribution of learned values, we held the posterior value histories fixed and set \(\rho_k=0\); the resulting mean absolute change in predicted choice probability was 2.6--3.6 percentage points in the fast state compared with 19.1--24.4 percentage points in the slow state.

After feedback, the chosen action's value incorporated 54.6--80.5\% of the reward prediction error in the fast state, compared with at most 0.9\% in the slow state. The corresponding posterior mean absolute update per trial was 0.215--0.304 in the fast state and 0--0.0028 in the slow state. In the Sailer group, for instance, the fast learning rate was 0.770 (95\% CI \([0.277,1.000]\)), whereas the slow learning rate was zero (95\% CI \([0,0.0084]\)). Because the model carries a single \(Q\) function across state switches, values learned rapidly while participants follow the stimulus in the fast state can subsequently guide choices in the slow state, when new feedback barely revises them.

\begin{figure}[tbp]
    \centering
    \includegraphics[width=\linewidth]{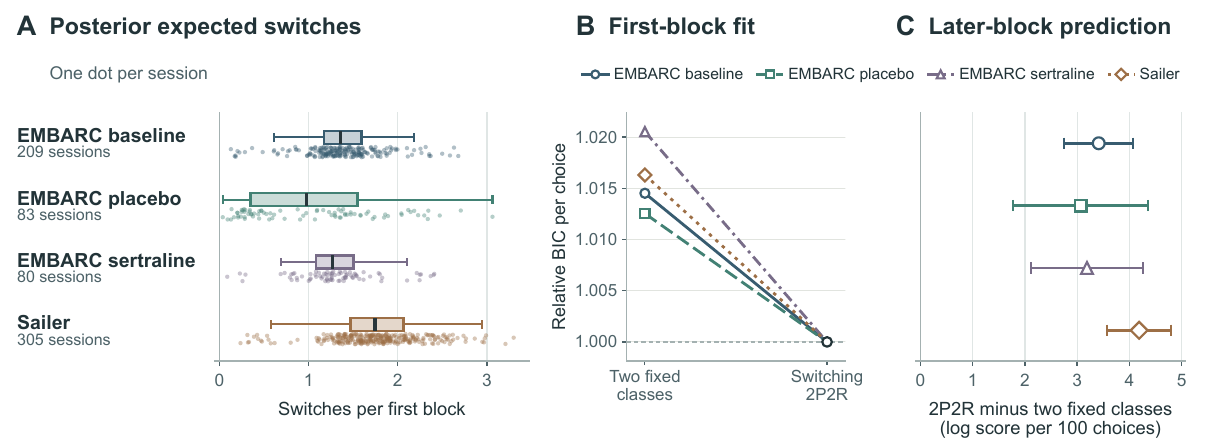}
    \caption{\textbf{Fixed participant classes and within-session switching
    in the PRT.}
    \textbf{A}. Posterior expected number of first-block switches under
    2P2R. Each dot represents one session.
    \textbf{B}. First-block BIC per choice relative to switching 2P2R,
    set to 1 within each group.
    \textbf{C}. Log-score gain for switching 2P2R over two fixed classes
    per 100 held-out choices, with participant-paired 95\% confidence
    intervals.}
    \label{fig:prt-fixed-classes}
\end{figure}

To assess whether stable differences between participants could explain the
apparent switching, we fitted a two-class model separately in each PRT
group. We fixed both transition probabilities at zero and re-estimated the
class proportion, both choice policies, both learning rates, and the shared
initial value from the first block. To predict later choices, we carried
forward each participant's posterior class probabilities and both
class-specific value histories, updating them after each observed trial.
Under switching 2P2R, the median posterior expected number of first-block
switches ranged from 0.97 in EMBARC placebo to 1.75 in Sailer
(Figure~\ref{fig:prt-fixed-classes}A). The fixed-class model had
1.3--2.1\% higher BIC per choice across the four groups
(Figure~\ref{fig:prt-fixed-classes}B). Allowing switching also improved the
log score by 3.07--4.19 units per 100 held-out choices, with all four
paired 95\% confidence intervals above zero
(Figure~\ref{fig:prt-fixed-classes}C). Thus, within-session changes helped predict later choices beyond what the two fixed participant classes could explain.

\section{Application to the Iowa gambling task}
\label{sec:igt-data}

\begin{figure}[tbp]
\centering
\includegraphics[width=\linewidth,height=.72\textheight,keepaspectratio]{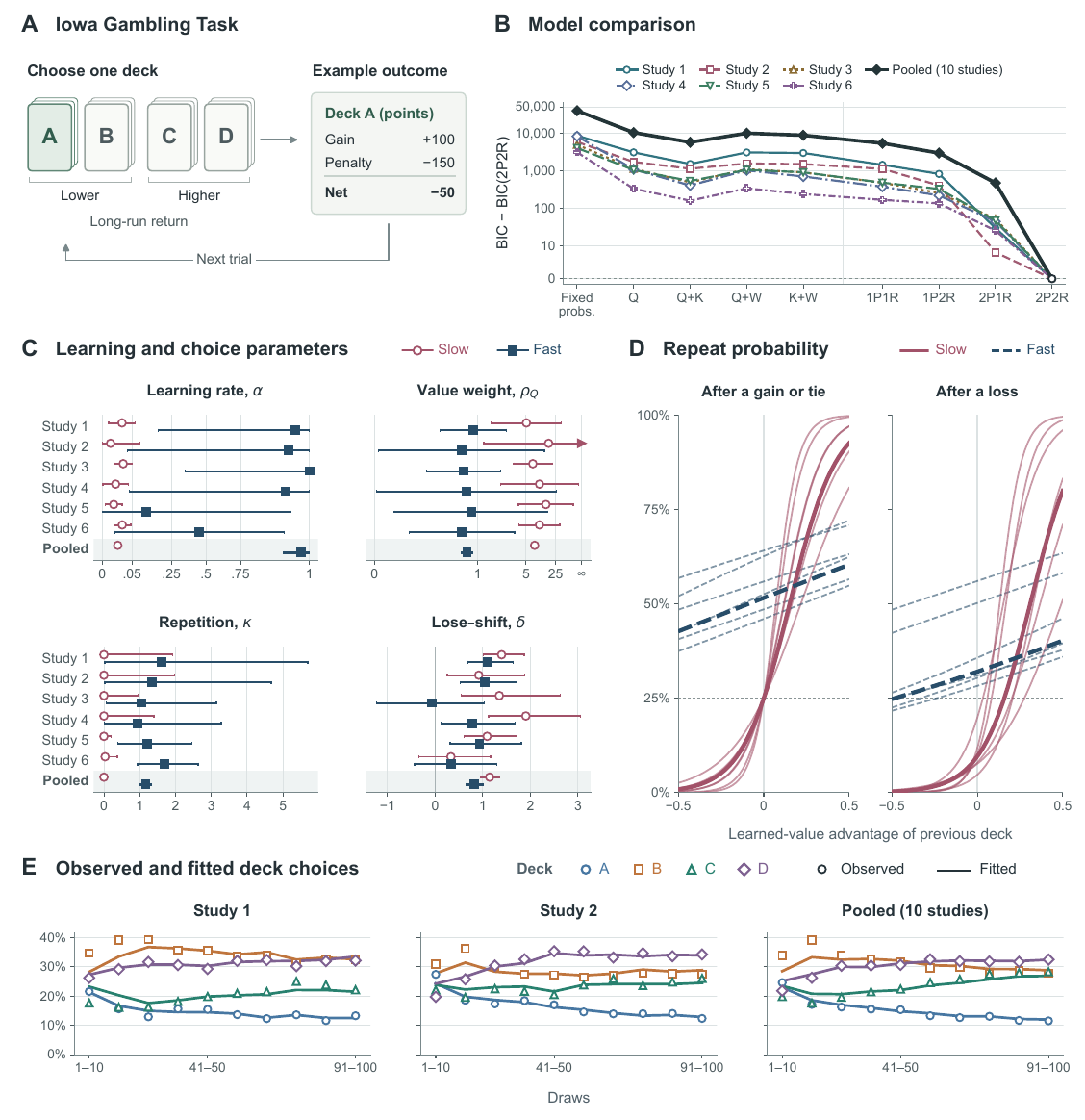}
\caption{\textbf{Learning rates and deck choice in six IGT studies and a pooled analysis of all ten.}
\textbf{A}. An example draw and its net payoff.
\textbf{B}. BIC differences relative to 2P2R within each analysis. The dark line shows the pooled fit. Positive values favor 2P2R. The vertical scale is linear through 10 and logarithmic above 10. Each BIC penalty uses the number of draws in that fit.
\textbf{C}. Slow-state (open circles) and fast-state (filled squares) estimates with pointwise 95\% confidence intervals from 100 participant bootstrap samples per analysis. Resampling preserved each study's sample size. The shaded row gives the pooled estimates. The \(\alpha\) and \(\rho_Q\) axes use nonlinear spacing. An arrow marks an unbounded upper endpoint.
\textbf{D}. Fitted probabilities of repeating the previous deck after a single draw from it, with the other three deck values held equal. Thin curves show Studies~1--6 and thick curves the pooled fit. The dotted line marks \(1/4\).
\textbf{E}. Observed deck-choice proportions (symbols) and one-step fitted probabilities (lines) for Studies~1 and~2 and the pooled fit. Each point averages participant proportions over the available draws in a ten-draw bin, up to draw~100.}
\label{fig:igt-states}
\end{figure}

In the Iowa Gambling Task (IGT), participants draw repeatedly from four decks. Decks A and B offer larger immediate gains but lower long-run returns than C and D (Figure~\ref{fig:igt-states}A) \citep{bechara1994}. Six studies in the collection of \citet{steingroever2015igt} had at least 40 sessions and contributed 57,200 choices from 523 healthy participants.

In descending order of sample size, the studies were Horstmann (Study~1, \(n=162\)), Wood (Study~2, \(n=153\)), the two Steingroever datasets (Study~3, \(n=70\) and Study~4, \(n=57\)), Wetzels (Study~5, \(n=41\)), and Maia and McClelland (Study~6, \(n=40\)). For a pooled analysis, we included these six studies and the four smaller samples in the collection, giving 617 participants and 66,525 choices across all ten studies.

Each participant completed one session of 95, 100, or 150 draws. We fitted 1P1R, 1P2R, 2P1R, and 2P2R separately to Studies~1--6 and then to all ten studies together. The pooled fit shared one set of parameters across studies and participants. In every RL fit, deck values and choice histories started at zero for each participant, giving all four decks equal initial choice probabilities. We treated all four decks as available throughout. The policy in equation~\eqref{eq:igtpolicy} uses learned deck values (\(Q\)), consecutive draws from the same deck (\(K\)), and a loss on the preceding draw (\(W\)). We compared the four models with four single-policy baselines using \(Q\), \(Q+K\), \(Q+W\), or \(K+W\), and a fifth baseline with constant deck probabilities.

Of the nine models, 2P2R had the lowest BIC and 2P1R the second lowest in each of Studies~1-6 and in the pooled analysis (Figure~\ref{fig:igt-states}B). The BIC increase from sharing the learning rate across policies ranged from 8.1 units in Study~2 to 53.1 in Study~3. In Study~5, BIC was 12,533.7 for 2P2R and 12,581.9 for 2P1R, a difference of 48.2 units. Sharing the policy across rates raised BIC by 137.1-828.1 units across the six studies. In the pooled analysis, BIC was 140,035 for 2P2R. Sharing the rate raised BIC by 477 units (0.72 per 100 draws), and sharing the policy raised it by 2,968 units.

Across Studies~1--6, the estimated learning rate in the slow state ranged from 0.004 to 0.025 (Figure~\ref{fig:igt-states}C). 
The fast-state learning rate ranged from 0.967 to 1.000 in Studies~1-–4, compared with 0.106 in Study 5
and 0.451 in Study~6.

In all six studies, learned values carried substantially more weight in the slow state (\(\hat\rho_{Q,0}=5.07\)--\(15.45\)) than in the fast state (\(\hat\rho_{Q,1}=0.60\)--\(0.87\)), whereas repetition weights showed the opposite pattern (\(\hat\kappa_0=0\)--\(0.03\) versus \(\hat\kappa_1=0.94\)--\(1.68\)). In the pooled fit, the value weights were 7.26 and 0.72 in the slow and fast states, respectively, while the repetition weights were 0 and 1.16. Echoing the exploration--exploitation pattern found in the PRT, participants updated deck values rapidly when relying on alternative cues (here, short-term deck repetition), but revised those values much more slowly when exploiting learned values.

To compare the two policies, suppose the participant switched to deck \(j\) on draw \(t-1\). On draw \(t\), its repetition trace is \(K_t(j)=1\), and \(w=W_t(j)\) indicates whether the preceding draw produced a net loss (\(w=1\)) or a gain or tie (\(w=0\)). Give each of the other three decks the same learned value \(q\), so that \(x=Q_t(j)-q\) is the previous deck's value advantage over each alternative. Equation~\eqref{eq:igtpolicy} then gives the repeat probability in state \(k\),
\begin{equation*}
 p_k(x,w)=\frac{\exp(\rho_{Q,k}x+\kappa_k-\delta_k w)}
                    {3+\exp(\rho_{Q,k}x+\kappa_k-\delta_k w)} .
\end{equation*}
After a gain or tie at equal deck values, repeat probabilities ranged from 46.1\% to 64.2\% in the fast state and from 25.0\% to 25.6\% in the slow state across Studies~1--6 (Figure~\ref{fig:igt-states}D). In the pooled fit these probabilities were 51.7\% and 25.0\%, respectively. Across studies, the state that updated values faster also favored repeating the previous deck after a gain or tie, even when the decks had equal learned values. In the slower-learning state, the decision to repeat depended more strongly on the previous deck's learned advantage.

The pooled estimate of the loss weight was \(0.003\) (95\% CI \([0.000,0.144]\)). The study-specific estimates ranged from 0 to 0.021 in Studies~1, 2, and~4 and from 1.25 to 1.46 in Studies~3, 5, and~6. A loss could also change the next choice through \(\delta_k\). In Study~1, for example, a loss and a tie had the same learning target (\(\hat\lambda=0\)), yet at equal deck values the fast-state repeat probability fell from 62.7\% after a tie to 35.7\% after a loss.

As an in-sample check, we compared observed deck-choice proportions with one-step predictions based on each participant's preceding choices and payoffs (Figure~\ref{fig:igt-states}E). Across the four decks and ten bins covering the first 100 draws, the root mean squared discrepancy was 2.0 percentage points in Study~1, 1.6 in Study~2, and 1.8 in the pooled fit.

\section{Simulation studies}
\label{sec:simulations}
We tested whether STARS-RL could recover rate switching alone (1P2R), policy switching alone (2P1R) or both (2P2R). Both tasks used \((\alpha_0,\alpha_1)=(0.01,0.50)\) for two rates and \(\alpha=0.08\) for one. For each generating model and each of two sample sizes \(N \in \{60, 120\} \), we simulated 200 independent datasets per task. Participants shared the generating parameters and each made 100 choices.

We fitted all four models in Table~\ref{tab:nested} to the observed records, estimating all free parameters by exact likelihood for one rate or particle-based MC-MLE for two rates. We ranked fits by \(\mathrm{BIC}_m=-2\hat\ell_m+d_m\log(100N)\), where \(\hat\ell_m\) is the maximised marginal choice log likelihood and \(d_m\) counts free parameters. Parameter summaries include all available estimates regardless of BIC rank.

\subsection{Probabilistic reward task}
\label{sec:prt-simulation}

In each simulated PRT session, 50 rich and 50 lean stimuli were presented in random order.  Correct rich and lean responses earned reward with probabilities \(0.75\) and \(0.25\), respectively. Errors earned zero reward.
The policy coefficients \((\gamma,\rho,\zeta)\) in equation~\eqref{eq:prtchoice} were \((0.10,3.00,0.85)\) and \((1.50,1.00,0.75)\) for states~0 and~1, respectively, or \((0.80,2.00,0.80)\) for a shared policy. We set \(Q_1=0.10 I_2\) and \((\nu_1,c_{01},c_{10})=(0.85,0.01,0.02)\).

\subsubsection{Model recovery}
\label{sec:prt-sim-model-recovery}
\begin{figure}[htbp]
\centering
\includegraphics[trim=2bp 7bp 5bp 33bp,clip,width=\linewidth]{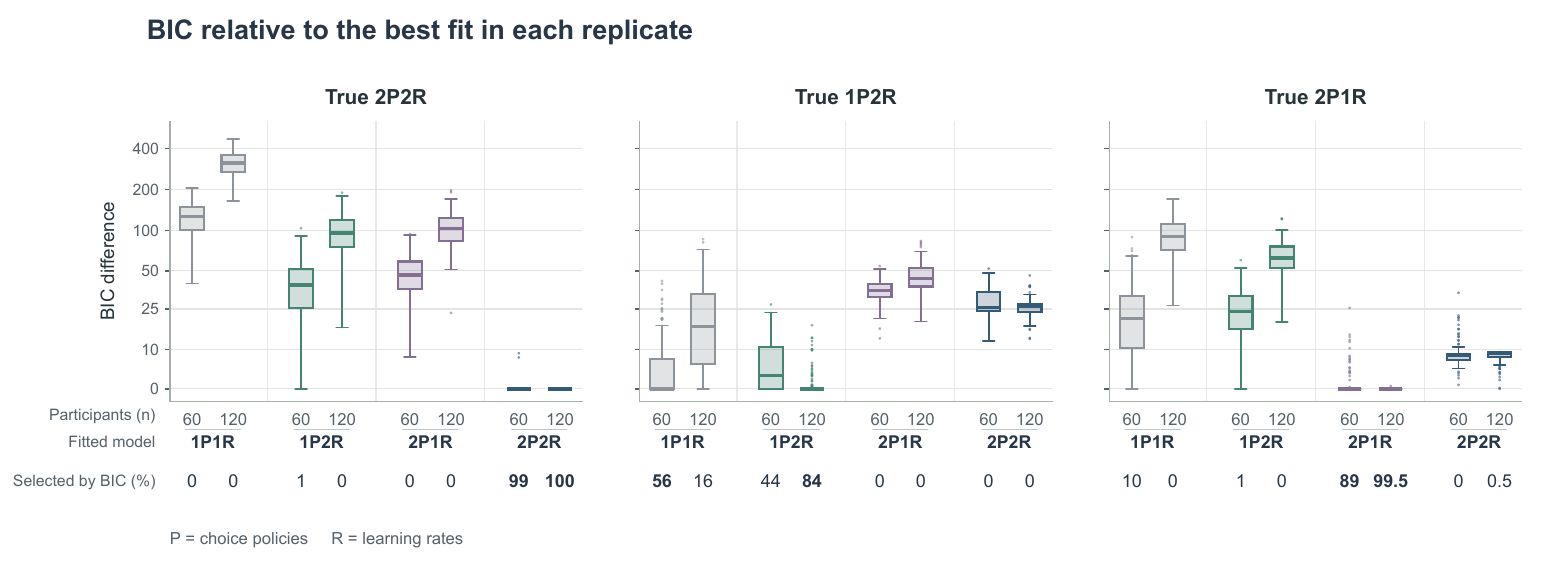}
\caption{\textbf{BIC recovery of policy and learning-rate switching in the PRT.} Each column shows a generating model. BIC differences are relative to the best fit in each replicate. Percentages give selection frequencies. }
\label{fig:prt-sim-bic}
\end{figure}

When both mechanisms switched, BIC recovered 2P2R in 99\% of datasets at \(N=60\) and 100\% at \(N=120\) (Figure~\ref{fig:prt-sim-bic}). For policy switching alone, recovery rose from 89\% to 99.5\%. BIC selected an extra rate twice at \(N=60\) and once at \(N=120\). For rate switching alone, recovery rose from 44\% to 84\%, and BIC selected ordinary RL in every remaining replicate. With a shared policy, the states make identical predictions at a given value table. Their different rates become evident only through later choices.

\subsubsection{Parameter recovery}
\label{sec:prt-sim-parameter-recovery}
\begin{figure}[htbp]
\centering
\includegraphics[trim=3bp 7bp 5bp 40bp,clip,width=\linewidth]{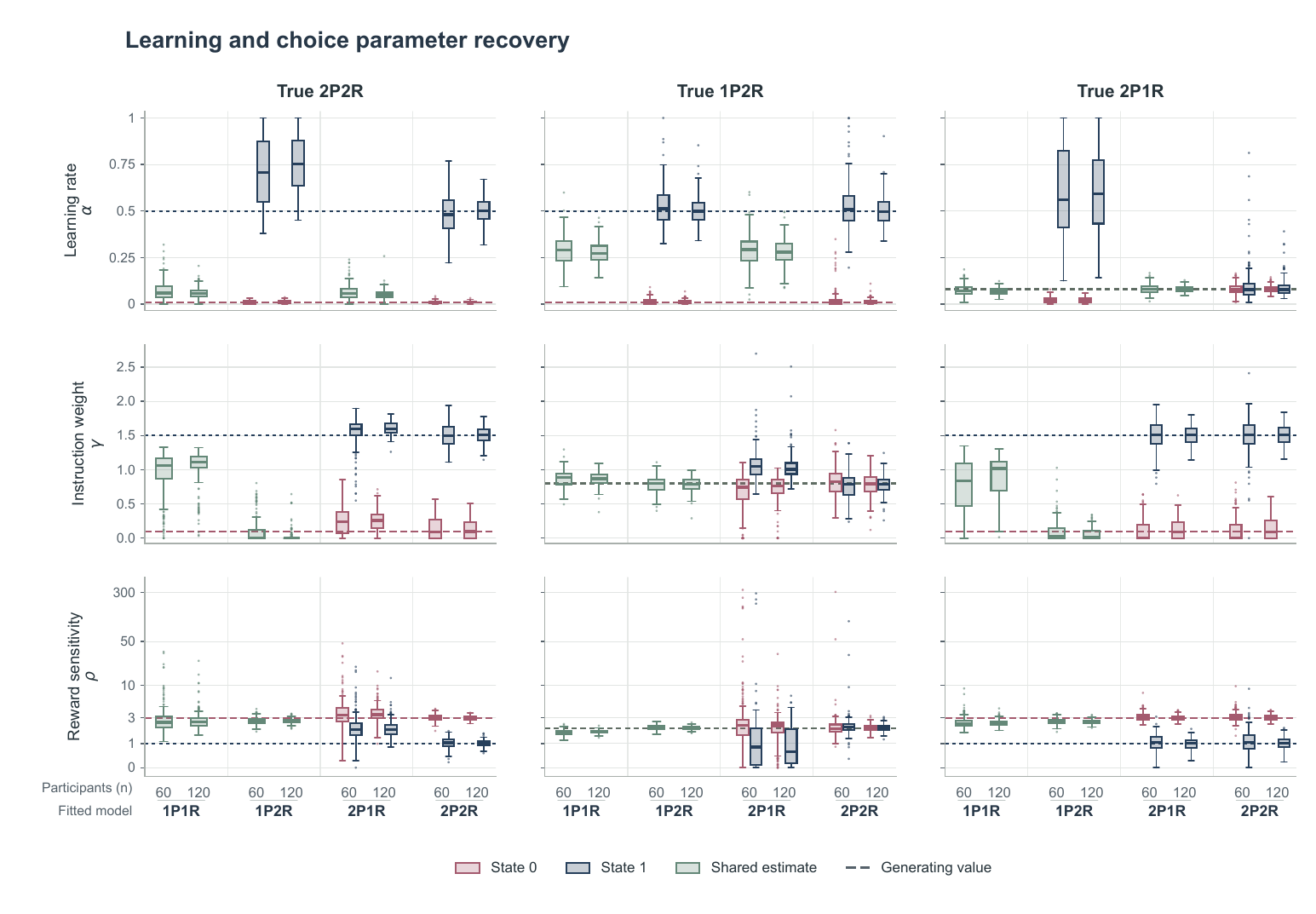}
\caption{\textbf{Recovery of learning rate, instruction weight and reward sensitivity in the PRT.} Rose and blue boxes give estimates for states~0 and~1, and green boxes give estimates of a shared parameter. Dashed lines mark the generating values. In the two-rate generating conditions, the larger fitted rate identifies state~1 in a two-rate fit. Under equal generating rates, two-policy fits are aligned by instruction weight. Reward sensitivity is displayed on an inverse hyperbolic sine scale.}
\label{fig:prt-sim-parameters}
\end{figure}

When we fitted the full model to data generated by 2P2R, the median learning-rate estimates were \((0.009,0.481)\) at \(N=60\) and \((0.010,0.502)\) at \(N=120\) (Figure~\ref{fig:prt-sim-parameters}). At \(N=120\), the median instruction weights were \(0.096\) and \(1.510\), close to their generating values of \(0.10\) and \(1.50\). The median reward sensitivities were \(2.980\) and \(0.999\), compared with \(3.00\) and \(1.00\). In the rate-only condition at \(N=60\), fitting 1P2R gave median rates of \(0.011\) and \(0.513\), including the 112 datasets for which BIC favoured ordinary RL.

The policy-only condition shows how imposing a common choice rule can produce an apparent rate difference. At \(N=120\), the true rate was \(0.08\) in both states, yet the one-policy, two-rate fit gave median rates of \(0.023\) and \(0.592\). Allowing the policies to differ in the full model gave a median signed rate difference \(\hat\alpha_1-\hat\alpha_0\) of \(0.000\) (interquartile range \(-0.023\) to \(0.023\)). For this comparison we labelled state~1 by its larger instruction weight, allowing its estimated rate to fall on either side of the state~0 rate.

\subsection{Iowa Gambling Task}
\label{sec:igt-simulation}

We assigned each simulated participant one of the three payoff schedules used in the original IGT studies \citep{steingroever2015igt}.
Net gains, ties, and net losses gave learning targets of \(1\), \(0\), and \(-0.50\). In equation~\eqref{eq:igtpolicy}, the weights \((\rho_Q,\kappa,\delta)\) on deck value, repetition, and the preceding loss approximated the pooled IGT fits. The shared policy used \((2.00,0.30,0.55)\). The two policies used \((7.00,0,1.15)\) in state~0 and \((0.75,1.15,0.80)\) in state~1, making state~0 more sensitive to value and state~1 more inclined to repeat. We set the forgetting and repetition decay rates to \((\phi_Q,\xi)=(0.035,0.50)\) and the initial and transition probabilities to \((\nu_1,c_{01},c_{10})=(0.27,0.014,0.022)\).

\subsubsection{Model and state recovery}
\begin{figure}[htbp]
\centering
\includegraphics[trim=5bp 30bp 5bp 32bp,clip,width=\linewidth]{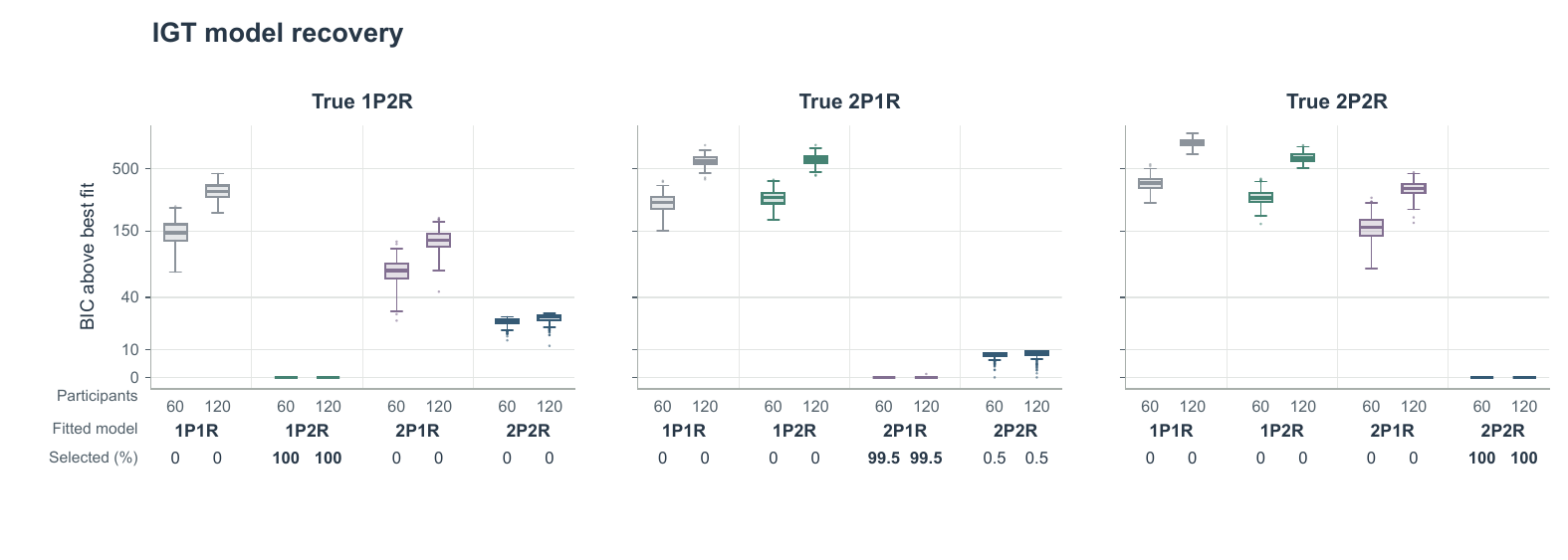}
\caption{\textbf{BIC recovery of policy and learning-rate switching in the IGT.} Each column shows a generating model. Boxes show each fitted model's BIC minus the lowest BIC in the same dataset. Percentages give selection frequencies across 200 datasets at each sample size.}
\label{fig:igt-sim-bic}
\end{figure}

At each sample size, BIC identified rate switching alone (1P2R) and joint switching (2P2R) in all 200 datasets. When only the policy switched (2P1R), BIC selected 2P1R in 199 of 200 datasets at each sample size and selected 2P2R once (Figure~\ref{fig:igt-sim-bic}). For data generated by 2P2R, the median BIC advantage over the best competing model increased from 160.5 at \(N=60\) to 339.8 at \(N=120\). At \(N=120\), assigning each draw to the state with the higher full-record posterior probability correctly classified 94.4\% of slow-state draws and 88.9\% of fast-state draws on average.

\subsubsection{Parameter recovery}
\begin{figure}[htbp]
\centering
\includegraphics[trim=5bp 10bp 5bp 42bp,clip,width=\linewidth]{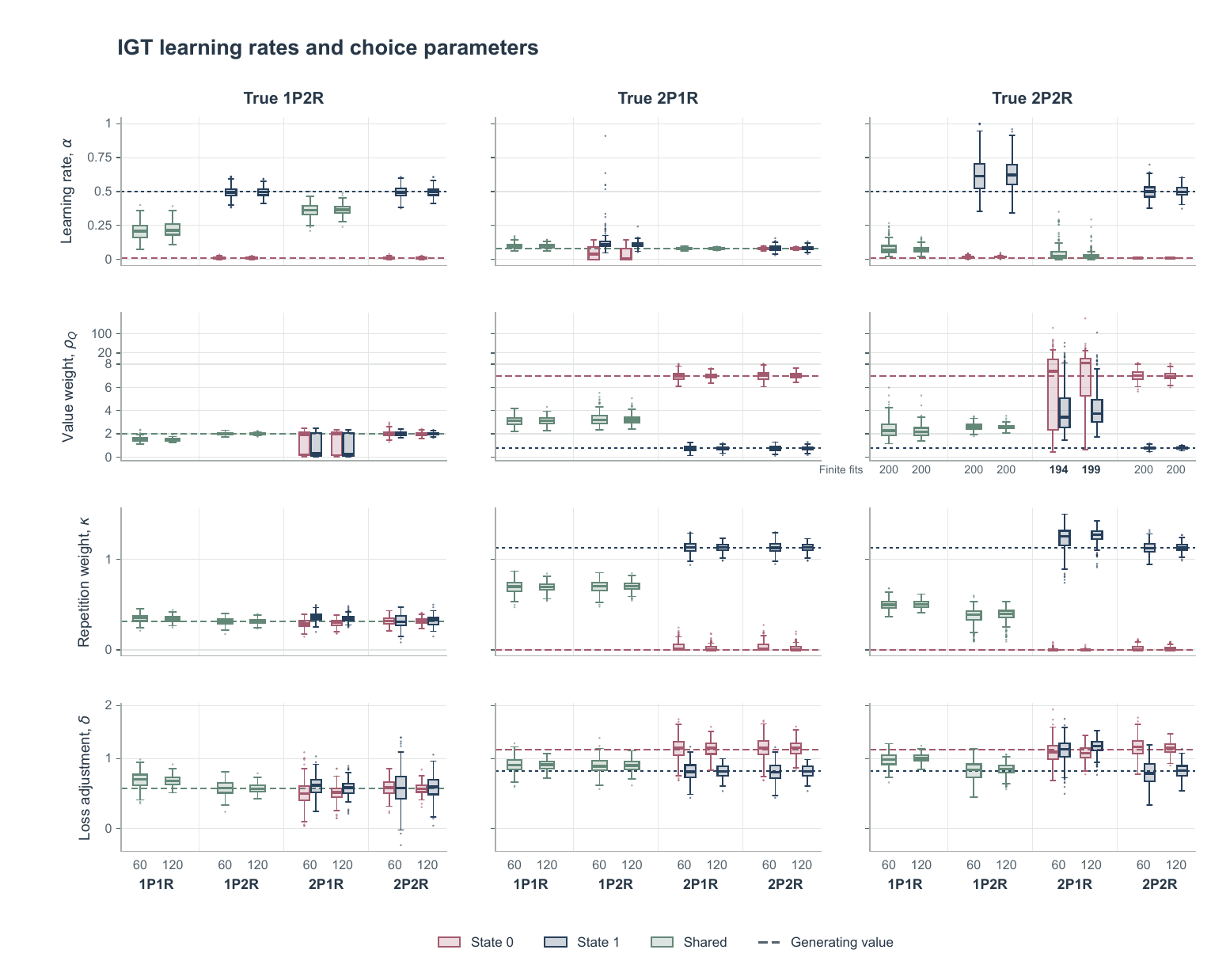}
\caption{\textbf{Recovery of learning rates and choice-policy weights in the IGT.} Rows show the learning rate \(\alpha\), value weight \(\rho_Q\), repetition weight \(\kappa\), and immediate loss coefficient \(\delta\). Rose and blue denote states~0 and~1, green denotes a shared parameter, and dashed lines mark generating values. When both truth and fit have two rates, the higher rate identifies state~1. Under a shared generating rate, the larger repetition weight identifies state~1 in two-policy fits. Counts beneath \(\rho_Q\) in the right column give the number of finite estimates.}
\label{fig:igt-sim-parameters}
\end{figure}

When both mechanisms switched, the median 2P2R estimates of the slow and fast rates were \((0.010,0.501)\) at \(N=60\) and \((0.010,0.495)\) at \(N=120\), close to the generating rates of \(0.01\) and \(0.50\) (Figure~\ref{fig:igt-sim-parameters}). At \(N=120\), the median value weights were \(6.94\) and \(0.77\) in the slow and fast states, respectively. The corresponding repetition weights were \(0.00\) and \(1.15\), and the coefficients for a loss on the preceding draw were \(1.17\) and \(0.81\).

When only the policy switched, the true learning rate was \(0.08\) in both states. At \(N=120\), fitting two rates under a shared policy (1P2R) gave median rates of \(0.004\) and \(0.106\). Allowing separate policies (2P2R) gave a median signed rate difference \(\hat\alpha_1-\hat\alpha_0\) of \(0.003\) (interquartile range \(-0.007\) to \(0.013\)). For this comparison, the larger repetition weight identified state~1, so the estimated rate difference could have either sign.

\section{Discussion}
\label{sec:discussion}

A participant who begins repeating a rewarded choice may have updated more strongly from the latest outcome, become more reliant on previously learned values, or both. Because these mechanisms yield distinct predictions for subsequent choices, \stars{} disentangles them by allowing the pre-choice latent state to govern both the choice policy on that trial and the learning rate applied to the resulting feedback. Comparing all four nested models directly tests whether a second learning rate improves fit and prediction once the choice policy is free to switch, and vice versa.

This distinction changes how the likelihood must be computed. With a common rate, the observed choices and rewards determine the value history, and an exact HMM forward recursion suffices. With two rates, two paths ending in the same state can carry different values into the next trial. Starting from the common-rate fit, we use particle filtering and ancestor tracing to sample plausible histories, then replay those histories to update the parameters by Monte Carlo maximum likelihood. Refreshing the paths as the fit changes and scoring competing fits with independent filters makes it possible to compare policy and rate restrictions on the same observed choices.

In both tasks, participants' choices depended most strongly on accumulated values in the state that revised them least. In the PRT, the fast state favored the key matching the stimulus and updated its value rapidly after feedback, whereas the slow state drew more heavily on earlier rewards; allowing a second learning rate improved out-of-sample prediction in later blocks across all four groups, even when two policies were already included. In the IGT, the fast state favored returning to the previous deck after a gain or tie even when decks had equal learned values, whereas repeating a deck in the slow state depended more strongly on its learned advantage. All six individual IGT studies and the pooled analysis favored the full 2P2R model by BIC. 
Taken together, these results point to a task-general exploration--exploitation coupling: although the specific non-value cues differed across tasks, participants consistently updated values rapidly in the exploratory state and much more slowly when exploiting accumulated values. This pattern suggests that human learners jointly regulate both how they choose and how quickly they incorporate new feedback as they shift between exploratory and exploitative modes.

The simulations also show where the two mechanisms can be distinguished. When both switched, BIC recovered the full model in 99-100\% of PRT datasets and all IGT datasets. Our latent states reflect patterns inferred solely from choice data. Although the estimated learning rates distinguish and order the two states, establishing whether a participant was exploring, lapsing, or deliberately shifting strategy would require independent evidence. Incorporating additional trial-level measurements, such as response times \citep{bian2025} and, where available, trial-level neural signals, could further sharpen state identification and clarify the cognitive mechanisms underlying these transitions.


\section*{Supplementary materials}
Supplementary Section~\ref{sec:supp-derivations} derives the common-rate backward sampler, the particle weights, and the Monte Carlo likelihood update. Supplementary Section~\ref{sec:supp-estimates} reports the 2P2R parameter estimates and 95\% bootstrap confidence intervals for both tasks.
\printbibliography

@article{guo2025,
  author  = {Guo, Xingche and Zeng, Donglin and Wang, Yuanjia},
  title   = {{HMM} for discovering decision-making dynamics using reinforcement learning experiments},
  journal = {Biostatistics},
  year    = {2025},
  volume  = {26},
  number  = {1},
  pages   = {kxae033},
  doi     = {10.1093/biostatistics/kxae033}
}

@article{li2024,
  author  = {Li, Jing-Jing and Shi, Chengchun and Li, Lexin and Collins, Anne G. E.},
  title   = {Dynamic noise estimation: A generalized method for modeling noise fluctuations in decision-making},
  journal = {Journal of Mathematical Psychology},
  year    = {2024},
  volume  = {119},
  pages   = {102842},
  doi     = {10.1016/j.jmp.2024.102842}
}

@article{bian2025,
  author  = {Bian, Yuan and Guo, Xingche and Wang, Yuanjia},
  title   = {Joint modeling for learning decision-making dynamics in behavioral experiments},
  journal = {The Annals of Applied Statistics},
  year    = {2025},
  volume  = {19},
  number  = {4},
  pages   = {3372--3393},
  doi     = {10.1214/25-AOAS2112}
}

@misc{venditto2024,
  author       = {Venditto, Sarah Jo C. and Miller, Kevin J. and Brody, Carlos D. and Daw, Nathaniel D.},
  title        = {Dynamic reinforcement learning reveals time-dependent shifts in strategy during reward learning},
  howpublished = {eLife},
  year         = {2024},
  doi          = {10.7554/eLife.97612.2}
}

@article{wilson2014,
  author  = {Wilson, Robert C. and Geana, Andra and White, John M. and Ludvig, Elliot A. and Cohen, Jonathan D.},
  title   = {Humans use directed and random exploration to solve the explore--exploit dilemma},
  journal = {Journal of Experimental Psychology: General},
  year    = {2014},
  volume  = {143},
  number  = {6},
  pages   = {2074--2081},
  doi     = {10.1037/a0038199}
}

@article{ebitz2018,
  author  = {Ebitz, R. Becket and Albarran, Eddy and Moore, Tirin},
  title   = {Exploration disrupts choice-predictive signals and alters dynamics in prefrontal cortex},
  journal = {Neuron},
  year    = {2018},
  volume  = {97},
  number  = {2},
  pages   = {450--461.e9},
  doi     = {10.1016/j.neuron.2017.12.007}
}

@article{huys2013,
  author  = {Huys, Quentin J. M. and Pizzagalli, Diego A. and Bogdan, Ryan and Dayan, Peter},
  title   = {Mapping anhedonia onto reinforcement learning: a behavioural meta-analysis},
  journal = {Biology of Mood \& Anxiety Disorders},
  year    = {2013},
  volume  = {3},
  pages   = {12},
  doi     = {10.1186/2045-5380-3-12}
}

@book{sutton2018,
  author    = {Sutton, Richard S. and Barto, Andrew G.},
  title     = {Reinforcement Learning: An Introduction},
  edition   = {2nd},
  publisher = {MIT Press},
  year      = {2018},
  url       = {https://mitpress.mit.edu/9780262039246/reinforcement-learning/}
}

@article{worthy2013igt,
  author  = {Worthy, Darrell A. and Hawthorne, Melissa J. and Otto, A. Ross},
  title   = {Heterogeneity of strategy use in the {Iowa} gambling task: A comparison of win-stay/lose-shift and reinforcement learning models},
  journal = {Psychonomic Bulletin \& Review},
  year    = {2013},
  volume  = {20},
  number  = {2},
  pages   = {364--371},
  doi     = {10.3758/s13423-012-0324-9}
}

@article{worthy2014,
  author  = {Worthy, Darrell A. and Maddox, W. Todd},
  title   = {A comparison model of reinforcement-learning and win-stay-lose-shift decision-making processes: A tribute to {W. K. Estes}},
  journal = {Journal of Mathematical Psychology},
  year    = {2014},
  volume  = {59},
  pages   = {41--49},
  doi     = {10.1016/j.jmp.2013.10.001}
}

@article{bechara1994,
  author  = {Bechara, Antoine and Damasio, Antonio R. and Damasio, Hanna and Anderson, Steven W.},
  title   = {Insensitivity to future consequences following damage to human prefrontal cortex},
  journal = {Cognition},
  year    = {1994},
  volume  = {50},
  number  = {1--3},
  pages   = {7--15},
  doi     = {10.1016/0010-0277(94)90018-3}
}

@article{collins2014,
  author  = {Collins, Anne G. E. and Brown, Jaime K. and Gold, James M. and Waltz, James A. and Frank, Michael J.},
  title   = {Working memory contributions to reinforcement learning impairments in schizophrenia},
  journal = {Journal of Neuroscience},
  year    = {2014},
  volume  = {34},
  number  = {41},
  pages   = {13747--13756},
  doi     = {10.1523/JNEUROSCI.0989-14.2014}
}

@article{rabiner1989,
  author  = {Rabiner, Lawrence R.},
  title   = {A tutorial on hidden {Markov} models and selected applications in speech recognition},
  journal = {Proceedings of the IEEE},
  year    = {1989},
  volume  = {77},
  number  = {2},
  pages   = {257--286},
  doi     = {10.1109/5.18626}
}

@article{doucet2000,
  author  = {Doucet, Arnaud and Godsill, Simon and Andrieu, Christophe},
  title   = {On sequential {Monte Carlo} sampling methods for {Bayesian} filtering},
  journal = {Statistics and Computing},
  year    = {2000},
  volume  = {10},
  pages   = {197--208},
  doi     = {10.1023/A:1008935410038}
}

@article{kitagawa1996,
  author  = {Kitagawa, Genshiro},
  title   = {{Monte Carlo} filter and smoother for non-{Gaussian} nonlinear state space models},
  journal = {Journal of Computational and Graphical Statistics},
  year    = {1996},
  volume  = {5},
  number  = {1},
  pages   = {1--25},
  doi     = {10.1080/10618600.1996.10474692}
}

@article{gelfand1993,
  author  = {Gelfand, Alan E. and Carlin, Bradley P.},
  title   = {Maximum-likelihood estimation for constrained- or missing-data models},
  journal = {Canadian Journal of Statistics},
  year    = {1993},
  volume  = {21},
  number  = {3},
  pages   = {303--311},
  doi     = {10.2307/3315756}
}

@article{geyer1994,
  author  = {Geyer, Charles J.},
  title   = {On the convergence of {Monte Carlo} maximum likelihood calculations},
  journal = {Journal of the Royal Statistical Society, Series B (Methodological)},
  year    = {1994},
  volume  = {56},
  number  = {1},
  pages   = {261--274},
  doi     = {10.1111/j.2517-6161.1994.tb01976.x}
}

@article{byrd1995,
  author  = {Byrd, Richard H. and Lu, Peihuang and Nocedal, Jorge and Zhu, Ciyou},
  title   = {A limited memory algorithm for bound constrained optimization},
  journal = {SIAM Journal on Scientific Computing},
  year    = {1995},
  volume  = {16},
  number  = {5},
  pages   = {1190--1208},
  doi     = {10.1137/0916069}
}

@article{pizzagalli2005prt,
  author  = {Pizzagalli, Diego A. and Jahn, Allison L. and O'Shea, James P.},
  title   = {Toward an objective characterization of an anhedonic phenotype: a signal-detection approach},
  journal = {Biological Psychiatry},
  year    = {2005},
  volume  = {57},
  number  = {4},
  pages   = {319--327},
  doi     = {10.1016/j.biopsych.2004.11.026}
}

@article{trivedi2016embarc,
  author  = {Trivedi, Madhukar H. and McGrath, Patrick J. and Fava, Maurizio and Parsey, Ramin V. and Kurian, Benji T. and Phillips, Mary L. and Oquendo, Maria A. and Bruder, Gerard and Pizzagalli, Diego and Toups, Marisa and Cooper, Crystal and Adams, Phil and Weyandt, Sarah and Morris, David W. and Grannemann, Bruce D. and Ogden, R. Todd and Buckner, Randy and McInnis, Melvin and Kraemer, Helena C. and Petkova, Eva and Carmody, Thomas J. and Weissman, Myrna M.},
  title   = {Establishing moderators and biosignatures of antidepressant response in clinical care ({EMBARC}): Rationale and design},
  journal = {Journal of Psychiatric Research},
  year    = {2016},
  volume  = {78},
  pages   = {11--23},
  doi     = {10.1016/j.jpsychires.2016.03.001}
}

@article{guo2024prt,
  author  = {Guo, Xingche and Zeng, Donglin and Wang, Yuanjia},
  title   = {A semiparametric inverse reinforcement learning approach to characterize decision making for mental disorders},
  journal = {Journal of the American Statistical Association},
  year    = {2024},
  volume  = {119},
  number  = {545},
  pages   = {27--38},
  doi     = {10.1080/01621459.2023.2261184}
}

@article{sailer2024prt,
  author  = {Sailer, Uta and Wurm, Franz and Pfabigan, Daniela M.},
  title   = {Social and non-social feedback stimuli lead to comparable levels of reward learning and reward responsiveness in an online probabilistic reward task},
  journal = {Behavior Research Methods},
  year    = {2024},
  volume  = {56},
  pages   = {5161--5177},
  doi     = {10.3758/s13428-023-02255-6}
}

@article{steingroever2015igt,
  author  = {Steingroever, Helen and Davis, Hasker and Fridberg, Daniel J. and Horstmann, Annette and Kjome, Kimberly L. and Kumari, Veena and Lane, Scott D. and Maia, Tiago V. and McClelland, James L. and Pachur, Thorsten and Premkumar, Preethi and Stout, Julie C. and Wetzels, Ruud and Wood, Stacey and Worthy, Darrell A. and Wagenmakers, Eric-Jan},
  title   = {Data from 617 healthy participants performing the {Iowa Gambling Task}: A ``many labs'' collaboration},
  journal = {Journal of Open Psychology Data},
  year    = {2015},
  volume  = {3},
  number  = {1},
  pages   = {e5},
  doi     = {10.5334/jopd.ak}
}

@article{ito2009,
  author  = {Ito, Makoto and Doya, Kenji},
  title   = {Validation of Decision-Making Models and Analysis of Decision Variables in the Rat Basal Ganglia},
  journal = {Journal of Neuroscience},
  year    = {2009},
  volume  = {29},
  number  = {31},
  pages   = {9861--9874},
  doi     = {10.1523/JNEUROSCI.6157-08.2009}
}

@article{chen2021sex,
  title={Sex differences in learning from exploration},
  author={Chen, Cathy S and Knep, Evan and Han, Autumn and Ebitz, R Becket and Grissom, Nicola M},
  journal={Elife},
  volume={10},
  pages={e69748},
  year={2021},
  publisher={eLife Sciences Publications, Ltd}
}
\clearpage
\singlespacing
\renewcommand{\scriptsize}{\fontsize{8}{9.5}\selectfont}
\renewcommand{\footnotesize}{\fontsize{10}{12}\selectfont}
\setcounter{section}{0}
\setcounter{equation}{0}
\setcounter{table}{0}
\renewcommand{\thesection}{S\arabic{section}}
\renewcommand{\theequation}{S\arabic{equation}}
\renewcommand{\thetable}{S\arabic{table}}
\renewcommand{\theHsection}{supp.\arabic{section}}
\renewcommand{\theHsubsection}{\theHsection.\arabic{subsection}}
\renewcommand{\theHequation}{supp.\arabic{equation}}
\renewcommand{\theHtable}{supp.\arabic{table}}
\captionsetup{hypcap=false}
\setlength{\emergencystretch}{1em}
\pdfbookmark[0]{Supplementary materials}{supplement}

\begin{center}
{\Large\bfseries Supplementary materials for ``Disentangling learning-rate shifts from strategy switches in human reward learning''\par}
\end{center}

\section{Derivations for the estimation algorithm}
\label{sec:supp-derivations}
These derivations accompany the estimation algorithm in Section~\ref{sec:algorithm} of the main article. For participant \(i\), \(\mathcal D_i\) denotes the record of stimuli, choices, and feedback over \(T_i\) trials. Write \(J_i(\theta,u)\) for the joint contribution of the observed choices and state path \(u\) at parameter \(\theta\), and \(L_i(\theta)=\sum_u J_i(\theta,u)\) for the marginal likelihood. The reference parameter used to sample histories is \(\vartheta\).

\subsection{Backward sampling when the rates are equal}
\label{app:commonpaths}
At a common-rate reference the observed trial history determines \(v_t\). Given the observations through \(t\) and \(U_{t+1}=\ell\), the distribution of \(U_t\) is independent of later choices. Let \(f_t(k)\) be the filtered probability of state \(k\) after the choice on trial \(t\), and let \(c_{k\ell}\) be the transition probability from \(k\) to \(\ell\). Bayes' rule gives
\begin{equation}
 P_\vartheta(U_t=k\mid U_{t+1}=\ell,\mathcal D_i)
   =\frac{f_t(k)c_{k\ell}}{\sum_{j=0}^1 f_t(j)c_{j\ell}}.
 \label{eq:ffbs}
\end{equation}
Draw \(u_{T_i}\) from \(f_{T_i}\), then draw \(u_t\) backwards from this distribution until trial one. Repeat \(M\) times for exact posterior paths. With unequal rates, an earlier state also affects future choices through the value table. Tracing particle parents preserves that dependence.

\subsection{The incremental particle weight}
\label{app:particleweight}
For one incoming particle, let \(b_t(k)\) be the probability of the next state \(k\) before observing the choice and \(e_{t,k}^{\vartheta}(v_t)\) the probability of the observed choice at its current memory \(v_t\). Extending its path by \(k\) multiplies its joint probability by \(m_t(k)=b_t(k)e_{t,k}^{\vartheta}(v_t)\). The observation-informed proposal draws \(k\) with probability \(m_t(k)/\kappa_t\), where \(\kappa_t=\sum_\ell m_t(\ell)\). The importance weight for that extension is therefore
\begin{equation}
 \frac{\text{joint probability multiplier}}{\text{probability of drawing }k}
       =\frac{m_t(k)}{m_t(k)/\kappa_t}=\kappa_t .
 \label{eq:incrementalweight}
\end{equation}
Averaging \(\kappa_t\) with the normalized weights of the incoming histories gives the predictive probability of the observed action. Its particle estimate \(\widehat d_t\) supplies one factor of the marginal likelihood. Systematic resampling gives particle \(j\) an expected \(K w_t^{(j)}\) descendants and carries its memory with each copy.

\subsection{The likelihood ratio and parameter update}
\label{app:ratio}
Take a reference that assigns positive probability to each path that can contribute at the candidate \(\theta\). The exact posterior expectation of a complete-path likelihood ratio is
\begin{equation}
 \mathbb E_{\vartheta}\!\left[
   \frac{J_i(\theta,U_i)}{J_i(\vartheta,U_i)}\,\middle|\,\mathcal D_i\right]
 =\sum_{u:J_i(\vartheta,u)>0}
    \frac{J_i(\vartheta,u)}{L_i(\vartheta)}
    \frac{J_i(\theta,u)}{J_i(\vartheta,u)}
 =\frac{L_i(\theta)}{L_i(\vartheta)} .
 \label{eq:ratioidentity}
\end{equation}
Taking the log of each participant's mean ratio over \(M\) posterior paths and summing over participants gives the Monte Carlo objective in Section~\ref{sec:mcmle} of the main article. If the initial-state distribution is broadened for sampling, the denominator uses the actual reference that generated the paths.

Let \(z_{im}(\theta)=\log J_i(\theta,u_i^{(m)})-\log J_i(\vartheta,u_i^{(m)})\). Differentiating the log of the sum gives the score used by the optimiser,
\begin{equation}
 \nabla\widehat D_r(\theta)=
    \sum_{i,m}\omega_{im}(\theta)\,\nabla\log J_i(\theta,u_i^{(m)}),
 \qquad
 \omega_{im}(\theta)=\frac{\exp z_{im}(\theta)}{\sum_j\exp z_{ij}(\theta)} .
 \label{eq:mcscore}
\end{equation}
The derivative includes the effect of earlier feedback updates on later choices. The path effective sample size \(1/\sum_m\omega_{im}^2\) measures how many saved histories support a candidate for subject \(i\). If weights concentrate, reduce the step in the optimisation coordinates and recheck the gain \(\widehat D_r(\theta)-\widehat D_r(\theta^{(r)})\) on the same paths. Finite \(K\) limits how well the particle histories represent the posterior, and finite \(M\) adds uncertainty to the likelihood-ratio average. Independent filters quantify Monte Carlo variability at fixed parameters.
\clearpage
\section{Parameter estimates for the 2P2R model}
\label{sec:supp-estimates}
In the two-policy, two-rate (2P2R) model, state~0 has the slower learning rate and state~1 the faster rate. Brackets give pointwise 95\% confidence intervals from 100 participant-level bootstrap refits per analysis. On a scale respecting each parameter's support, we took the full-sample estimate \(\pm\,1.96\) bootstrap standard deviations and transformed both limits back.

\subsection{Probabilistic reward task}
\label{sec:supp-prt}
Each fit uses the first block of each session. All three EMBARC cohorts comprise participants with major depressive disorder. Sailer pools four feedback conditions.

\medskip
\noindent\begin{minipage}{\linewidth}
\captionof{table}{2P2R parameter estimates and 95\% confidence intervals for the four PRT cohorts.}\label{tab:supp-prt}
\centering\small\setlength{\tabcolsep}{2.7pt}
\begin{tabular*}{\linewidth}{@{}l@{\extracolsep{\fill}}cccc@{}}
\toprule
 & \multicolumn{3}{c}{EMBARC} & Sailer \\
\cmidrule(lr){2-4}
Parameter & \colhead{Baseline}{\(n=209\)} & \colhead{Placebo, week 1}{\(n=83\)} & \colhead{Sertraline, week 1}{\(n=80\)} & \colhead{All conditions}{\(n=305\)} \\
\midrule
\multicolumn{5}{@{}l}{\emph{Slow state (\(U_t=0\))}} \\
Learning rate (\(\alpha_0\)) & \stackstat{0.00758}{[0.000534,\,0.0227]} & \stackstat{0.00899}{[0,\,0.0366]} & \stackstat{0}{[0,\,0.000305]} & \stackstat{0}{[0,\,0.00844]} \\
Reward sensitivity (\(\rho_0\)) & \stackstat{3.011}{[2.198,\,4.237]} & \stackstat{3.589}{[2.413,\,5.612]} & \stackstat{3.439}{[2.722,\,4.415]} & \stackstat{2.662}{[1.984,\,3.648]} \\
Instruction weight (\(\gamma_0\)) & \stackstat{0}{[0,\,0.164]} & \stackstat{0}{[0,\,0.527]} & \stackstat{0}{[0,\,0.00945]} & \stackstat{0}{[0,\,0.0686]} \\
Value-mixing weight (\(\zeta_0\)) & \stackstat{1}{[0.944,\,1]} & \stackstat{0.770}{[0.532,\,0.985]} & \stackstat{1}{[0.955,\,1]} & \stackstat{0.952}{[0.789,\,1]} \\
\addlinespace[3pt]
\multicolumn{5}{@{}l}{\emph{Fast state (\(U_t=1\))}} \\
Learning rate (\(\alpha_1\)) & \stackstat{0.805}{[0.516,\,0.979]} & \stackstat{0.546}{[0.267,\,0.811]} & \stackstat{0.687}{[0.527,\,0.827]} & \stackstat{0.770}{[0.277,\,1]} \\
Reward sensitivity (\(\rho_1\)) & \stackstat{0.718}{[0.472,\,1.076]} & \stackstat{0.679}{[0.345,\,1.282]} & \stackstat{0.865}{[0.521,\,1.422]} & \stackstat{0.353}{[0.0111,\,2.109]} \\
Instruction weight (\(\gamma_1\)) & \stackstat{1.306}{[1.132,\,1.493]} & \stackstat{1.719}{[1.437,\,2.026]} & \stackstat{1.514}{[1.226,\,1.832]} & \stackstat{1.061}{[0.0358,\,3.502]} \\
Value-mixing weight (\(\zeta_1\)) & \stackstat{0.665}{[0.50005,\,0.939]} & \stackstat{0.986}{[0.633,\,1]} & \stackstat{0.896}{[0.545,\,1]} & \stackstat{1}{\text{---}^{a}} \\
\addlinespace[3pt]
\multicolumn{5}{@{}l}{\emph{Initial value and state probabilities}} \\
Initial value (\(q_0\)) & \stackstat{0}{[0,\,0.0102]} & \stackstat{0}{[0,\,0.0131]} & \stackstat{0}{[0,\,0]} & \stackstat{0}{[0,\,0.272]} \\
Initially fast (\(\nu_1\)) & \stackstat{0.893}{[0.800,\,0.960]} & \stackstat{0.880}{[0.721,\,0.978]} & \stackstat{0.870}{[0.742,\,0.959]} & \stackstat{0.865}{[0.445,\,1]} \\
Slow to fast (\(c_{01}\)) & \stackstat{0.00740}{[0.00344,\,0.0158]} & \stackstat{0.00966}{[0.00422,\,0.0220]} & \stackstat{0.00771}{[0.00323,\,0.0183]} & \stackstat{0.00974}{[0.00261,\,0.0357]} \\
Fast to slow (\(c_{10}\)) & \stackstat{0.0216}{[0.0134,\,0.0346]} & \stackstat{0.0112}{[0.00475,\,0.0260]} & \stackstat{0.0196}{[0.0100,\,0.0381]} & \stackstat{0.0327}{[0.000545,\,0.677]} \\
\bottomrule\end{tabular*}
\par\smallskip\raggedright\footnotesize
\textsuperscript{a} In 17 of the 100 Sailer refits, \(\rho_1=0\), so all values of \(\zeta_1\in[0.5,1]\) gave the same choice probabilities. The direct stimulus term \(\gamma_1\) still enters the policy. The dash marks the unavailable interval for \(\zeta_1\).
\end{minipage}\par
\clearpage
\subsection{Iowa Gambling Task}
\label{sec:supp-igt}
The six samples are Horstmann (Study~1, \(n=162\)), Wood (Study~2, \(n=153\)), the two Steingroever samples (Studies~3 and~4, \(n=70\) and~57), Wetzels (Study~5, \(n=41\)), and Maia and McClelland (Study~6, \(n=40\)). The pooled fit includes all ten studies (\(n=617\)). Bootstrap resampling preserved each study's sample size.

\medskip
\noindent\begin{minipage}{\linewidth}
\captionof{table}{State-specific learning rates and policy weights in the 2P2R IGT fits.}\label{tab:supp-igt-state}
\centering\small
\setlength{\tabcolsep}{1pt}
\sisetup{group-digits=none}
\begin{tabular*}{\linewidth}{@{\extracolsep{\fill}}l@{\hspace{5pt}}l
  S[table-format=1.5]@{\extracolsep{0pt}\hspace{3pt}}I
  @{\extracolsep{\fill}\hspace{6pt}}S[table-format=2.3]@{\extracolsep{0pt}\hspace{3pt}}I
  @{\extracolsep{\fill}\hspace{6pt}}S[table-format=1.4]@{\extracolsep{0pt}\hspace{3pt}}I
  @{\extracolsep{\fill}\hspace{6pt}}S[table-format=-1.4]@{\extracolsep{0pt}\hspace{3pt}}I@{}}
\toprule
 & & \multicolumn{2}{c}{Learning rate \(\alpha_k\)} &
  \multicolumn{2}{c}{Value weight \(\rho_{Q,k}\)} &
  \multicolumn{2}{c}{Repetition \(\kappa_k\)} &
  \multicolumn{2}{c@{}}{Lose--shift \(\delta_k\)} \\
\cmidrule(lr){3-4}\cmidrule(lr){5-6}\cmidrule(lr){7-8}\cmidrule(l){9-10}
Study & State &
  {\scriptsize Est.} & \text{95\% CI} &
  {\scriptsize Est.} & \text{95\% CI} &
  {\scriptsize Est.} & \text{95\% CI} &
  {\scriptsize Est.} & \text{95\% CI} \\
\midrule
1 & Slow & 0.0222 & [0.00237{,}\,0.0613] & 5.074 & [1.520{,}\,41.406] & 0 & [0{,}\,1.919] & 1.396 & [1.007{,}\,1.872] \\
 & Fast & 0.988 & [0.169{,}\,1] & 0.869 & [0.297{,}\,2.446] & 1.617 & [0.0244{,}\,5.696] & 1.105 & [0.681{,}\,1.640] \\
\addlinespace[3pt]
2 & Slow & 0.00388 & [0{,}\,0.0799] & 15.450 & [1.193{,}\,\infty) & 0 & [0{,}\,1.966] & 0.916 & [0.254{,}\,1.882] \\
 & Fast & 0.974 & [0.0353{,}\,1] & 0.602 & [0.000970{,}\,11.911] & 1.340 & [0.0232{,}\,4.676] & 1.039 & [0.531{,}\,1.715] \\
\addlinespace[3pt]
3 & Slow & 0.0249 & [0.00859{,}\,0.0494] & 6.682 & [3.120{,}\,19.436] & 0 & [0{,}\,0.970] & 1.348 & [0.546{,}\,2.626] \\
 & Fast & 1 & [0.344{,}\,1] & 0.642 & [0.174{,}\,2.008] & 1.042 & [0.0723{,}\,3.144] & -0.0677 & [-1.231{,}\,1.027] \\
\addlinespace[3pt]
4 & Slow & 0.0102 & [0.0000255{,}\,0.0384] & 9.208 & [2.008{,}\,2{,}040.3] & 0 & [0{,}\,1.391] & 1.905 & [1.122{,}\,3.054] \\
 & Fast & 0.967 & [0.0409{,}\,1] & 0.708 & [0.000263{,}\,27.649] & 0.941 & [0.0173{,}\,3.271] & 0.772 & [0.134{,}\,1.673] \\
\addlinespace[3pt]
5 & Slow & 0.00747 & [0.000453{,}\,0.0229] & 13.086 & [3.727{,}\,264.2] & 0 & [0{,}\,0.208] & 1.091 & [0.614{,}\,1.713] \\
 & Fast & 0.106 & [0{,}\,0.980] & 0.812 & [0.0234{,}\,14.620] & 1.204 & [0.394{,}\,2.456] & 0.933 & [0.315{,}\,1.812] \\
\addlinespace[3pt]
6 & Slow & 0.0227 & [0.00751{,}\,0.0458] & 9.185 & [3.828{,}\,36.099] & 0.0328 & [0{,}\,0.371] & 0.331 & [-0.346{,}\,1.160] \\
 & Fast & 0.451 & [0.00860{,}\,0.964] & 0.614 & [0.0747{,}\,3.218] & 1.682 & [0.942{,}\,2.634] & 0.337 & [-0.429{,}\,1.300] \\
\midrule
Pooled & Slow & 0.0137 & [0.0108{,}\,0.0170] & 7.260 & [6.482{,}\,8.173] & 0 & [0{,}\,0] & 1.145 & [0.960{,}\,1.348] \\
 & Fast & 0.996 & [0.962{,}\,1] & 0.717 & [0.608{,}\,0.843] & 1.165 & [1.016{,}\,1.324] & 0.817 & [0.644{,}\,1.006] \\
\bottomrule\end{tabular*}
\par\smallskip\raggedright\footnotesize The upper confidence limit for the slow-state value weight in Study~2 is unbounded.
\end{minipage}\par
\bigskip
\noindent\begin{minipage}{\linewidth}
\captionof{table}{Shared parameters and state probabilities in the 2P2R IGT fits.}\label{tab:supp-igt-shared}
\centering\small\setlength{\tabcolsep}{2.7pt}
\begin{tabular*}{\linewidth}{@{}l@{\extracolsep{\fill}}cccccc@{}}
\toprule
 & \multicolumn{3}{c}{Outcome and memory} & \multicolumn{3}{c}{State probabilities} \\
\cmidrule(lr){2-4}\cmidrule(l){5-7}
Study & \colhead{Loss weight}{\(\lambda\)} & \colhead{Forgetting}{\(\phi_Q\)} & \colhead{Repetition decay}{\(\xi\)} & \colhead{Initially fast}{\(\nu_1\)} & \colhead{Slow to fast}{\(c_{01}\)} & \colhead{Fast to slow}{\(c_{10}\)} \\
\midrule
1 & \stackstat{0}{[0,\,0.279]} & \stackstat{0.0392}{[0.0251,\,0.0562]} & \stackstat{0.821}{[0.382,\,1]} & \stackstat{0.302}{[0.0103,\,0.762]} & \stackstat{0.0124}{[0.00744,\,0.0186]} & \stackstat{0.0170}{[0.0107,\,0.0248]} \\
2 & \stackstat{0.0211}{[0,\,59.954]} & \stackstat{0.0112}{[0,\,0.0628]} & \stackstat{0.560}{[0.0406,\,0.993]} & \stackstat{0.213}{[0,\,0.705]} & \stackstat{0.0102}{[0.00332,\,0.0209]} & \stackstat{0.00892}{[0.00300,\,0.0180]} \\
3 & \stackstat{1.457}{[0.390,\,3.202]} & \stackstat{0.0612}{[0.0313,\,0.100]} & \stackstat{0.480}{[0.0399,\,0.943]} & \stackstat{0.253}{[0,\,0.795]} & \stackstat{0.0177}{[0.00910,\,0.0290]} & \stackstat{0.0162}{[0.00617,\,0.0309]} \\
4 & \stackstat{0.0117}{[0,\,1.465]} & \stackstat{0.0401}{[0.00264,\,0.119]} & \stackstat{0.373}{[0.0885,\,0.718]} & \stackstat{0.571}{[0.311,\,0.811]} & \stackstat{0.0105}{[0.00312,\,0.0221]} & \stackstat{0.0124}{[0.00311,\,0.0277]} \\
5 & \stackstat{1.314}{[0.0976,\,3.921]} & \stackstat{0.0477}{[0.0154,\,0.0966]} & \stackstat{0.484}{[0.200,\,0.774]} & \stackstat{0.437}{[0.222,\,0.665]} & \stackstat{0.00732}{[0.00116,\,0.0187]} & \stackstat{0.0111}{[0.00184,\,0.0281]} \\
6 & \stackstat{1.246}{[0.191,\,3.222]} & \stackstat{0.149}{[0.0523,\,0.285]} & \stackstat{0.785}{[0.432,\,0.988]} & \stackstat{0.267}{[0.109,\,0.465]} & \stackstat{0.0199}{[0.0109,\,0.0315]} & \stackstat{0.0280}{[0.0160,\,0.0431]} \\
\midrule
Pooled & \stackstat{0.00322}{[0,\,0.144]} & \stackstat{0.0376}{[0.0283,\,0.0482]} & \stackstat{0.530}{[0.447,\,0.612]} & \stackstat{0.327}{[0.276,\,0.380]} & \stackstat{0.0118}{[0.00993,\,0.0138]} & \stackstat{0.0137}{[0.0113,\,0.0164]} \\
\bottomrule\end{tabular*}
\end{minipage}\par
\end{document}